\documentclass[10pt,twocolumn,letterpaper]{article}
\def\withsupplement{}

\usepackage[pagenumbers]{cvpr}

\ifdefined\pdfsuppressptexinfo \pdfsuppressptexinfo=-1 \fi
\ifdefined\pdfinfoomitdate \pdfinfoomitdate=1 \fi
\ifdefined\pdftrailerid \pdftrailerid{} \fi

\usepackage{cuted}
\usepackage{caption}
\usepackage{tikz}
\usetikzlibrary{arrows.meta, positioning, calc, fit, backgrounds}
\usepackage{xspace}
\usepackage{multirow}

\graphicspath{{figures/panels/}}

\definecolor{stepink}{HTML}{22262E}
\tikzset{stepbadge/.style={circle, draw=stepink, line width=0.5pt, fill=white, text=stepink, inner sep=0pt, minimum size=1.15em, font=\fontsize{6}{6}\selectfont\bfseries}}
\DeclareRobustCommand{\stepnum}[1]{\tikz[baseline=(s.base)]\node[stepbadge] (s) {#1};}

\newcommand{\DE}{\ensuremath{\Delta E}\xspace}
\newcommand{\fg}{\mathrm{fg}}
\newcommand{\bg}{\mathrm{bg}}

\makeatletter
\newcommand{\suppref}{\@ifstar{\@suppref{the supplement}}{\@suppref{supplement}}}
\newcommand{\@suppref}[2]{\ifdefined\withsupplement\cref{#2}\else#1\fi}
\makeatother

\definecolor{cvprblue}{rgb}{0.21,0.49,0.74}
\usepackage[pagebackref,breaklinks,colorlinks,allcolors=cvprblue]{hyperref}
\hypersetup{pdftitle={EmbroiderAnything: Machine-Ready Embroidery Patterns from Images in the Wild}, pdfauthor={Rafael Bischof, Liu Zhenyuan, Nicola Spirig, Dominik Stoll, F\'abio Porf\'irio, Bernd Bickel}}
\newcommand{\codeurl}{https://github.com/rbischof/EmbroiderAnything}

\title{EmbroiderAnything \\ Machine-Ready Embroidery Patterns from Images in the Wild}

\author{Rafael Bischof$^*$ \quad Liu Zhenyuan$^*$ \quad Nicola Spirig \quad Dominik Stoll \quad F\'abio Porf\'irio \quad Bernd Bickel\\
ETH Z\"urich
}

\begin{document}
\maketitle
\begin{strip}
\vspace{-6pt}\centering
\input{figures/teaser_fab_loupe_tikz}
\captionsetup{hypcap=false}
\captionof{figure}{EmbroiderAnything converts images into machine-ready stitch files. Each panel shows an input image (upper left) and the embroidery sewn from our file (lower right), with a detail magnified three times.}
\captionsetup{hypcap=true}
\label{fig:teaser}
\end{strip}

\begin{abstract}
To sew an embroidery, a machine needs a stitch file, the list of needle positions, color changes, and thread cuts that it follows. 
Despite recent progress, turning an image into such a file, called digitizing, still requires drawing the stitch directions and segmenting the image into color regions by hand. We introduce EmbroiderAnything, which automatically generates embroidery patterns from images by deriving stitch directions and color regions from a combination of dense DINOv3 and color features. Guided by the premise that neither stitches nor segment boundaries should cross a salient edge, we compute the structure tensor of the DINOv3 features, whose magnitude induces a topography with ridges along salient edges. The iso-lines of this topography define the stitch directions, and a watershed seeded at the topography's local minima produces the segmentation. With a single parameter configuration selected in a user study, our method generates complete patterns for all 988 test images of the UHRSD dataset. Computing the segmentations and direction fields with standard baselines, including Segment Anything masks, raises LPIPS by 31 to 54\%, and replacing the DINOv3 features with CIELAB colors raises it by 4\%. Finally, we demonstrate physical feasibility by fabricating seven patterns of diverse subjects on a home embroidery machine.

\end{abstract}

\section{Introduction}
\label{sec:introduction}
\begin{figure*}[t]
\begin{minipage}[t]{\columnwidth}\vspace{0pt}
\centering
\setlength{\tabcolsep}{1pt}
\newlength{\vlmcw}\setlength{\vlmcw}{\dimexpr(\columnwidth-8pt)/5\relax}
\newcommand{\vlmcfull}[1]{\begin{tikzpicture}[baseline=(i.south)]
  \node[inner sep=0, anchor=south west] (i) {\includegraphics[width=\vlmcw]{vlm29_#1}};
  \begin{scope}[x={(i.south east)}, y={(i.north west)}]
    \draw[white, line width=0.9pt] (0.4091,0.4720) rectangle (0.6515,0.7229);
    \draw[black, line width=0.4pt] (0.4091,0.4720) rectangle (0.6515,0.7229);
  \end{scope}\end{tikzpicture}}
\newcommand{\vlmczoom}[1]{\includegraphics[width=\vlmcw]{vlm29_#1_zoom}}
\newcommand{\vlmclab}[2]{\parbox[t]{\vlmcw}{\centering\scriptsize #1\\#2}}
\begin{tabular}{@{}ccccc@{}}
  \vlmcfull{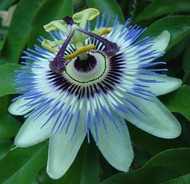} & \vlmcfull{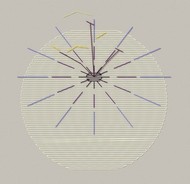} & \vlmcfull{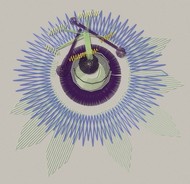} & \vlmcfull{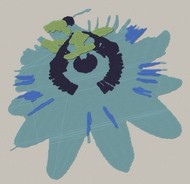} & \vlmcfull{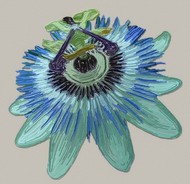} \\[-1.5pt]
  \vlmczoom{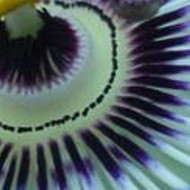} & \vlmczoom{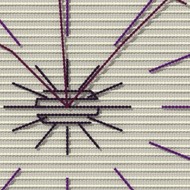} & \vlmczoom{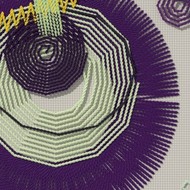} & \vlmczoom{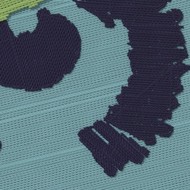} & \vlmczoom{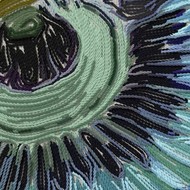} \\[1pt]
  \vlmclab{image}{99\,mm wide} & \vlmclab{Qwen3.8 27B}{} & \vlmclab{Opus 5.5}{} &
  \vlmclab{Fable 5.1}{} & \vlmclab{Ours}{}
\end{tabular}
\caption{Path-traced stitch files for a passionflower image (left), generated by three vision-language models and by our method. Bottom: the boxed region, enlarged.}
\label{fig:vlm-flower}

\end{minipage}\hfill
\begin{minipage}[t]{\columnwidth}\vspace{0pt}
\input{figures/shen}
\end{minipage}
\end{figure*}

{\let\thefootnote\relax\footnotetext{\raggedright $^*$Equal contribution.\newline Corresponding author: \href{mailto:rabischof@ethz.ch}{\texttt{rabischof@ethz.ch}}\newline Code: \href{\codeurl}{\texttt{github.com/rbischof/EmbroiderAnything}}}}%
An embroidery machine sews a picture from a stitch file of needle positions, color changes, and thread cuts, and converting an image into this file is called \emph{digitizing}. While commercial software can automatically fill logos and clip art at a fixed stitch angle in a zigzag pattern, going beyond these simple fills to digitize an in-the-wild image requires tedious manual work by an expert designer~\cite{zhenyuan2023embroidery}. In such images, colors vary continuously with shading and texture, and stitches must curve to follow 3D form. 
Current vision--language models can generate stitch files that draw schematic shapes or fill flat color regions with straight, parallel rows (\cref{fig:vlm-flower}).

Zhenyuan~\etal~\cite{zhenyuan2023embroidery} reduced digitizing to two hand-drawn inputs: a segmentation into color regions and a direction field specifying stitch orientations. Although their method automatically sews each region by interleaving two threads along the field to blend its colors, obtaining the segmentation and direction field remains a manual process that relies on an expert's judgment of where one region ends and which way the stitches should run. Little formal theory guides these choices. The closest precedent is a 1919 embroidery manual~\cite{shen1919xuehuan}, which prescribes stitch directions for two examples, a tiger's face and water (\cref{fig:shen}).

We automate digitizing from the input image to the stitch file, using salient edges, where a viewer perceives distinct objects or parts, to guide stitch directions and segment boundaries. Stitches should generally run along these edges, and segment boundaries should align with them. Detecting these edges requires more than color or object semantics alone: color gradients barely register the outline of the white paper bunny in front of the white dog in \cref{fig:luminance-bunny}, whereas object semantics miss fine color variations and surface textures, such as the knit of the cardigan in \cref{fig:luminance-knit}.

To capture both cues, we combine image colors with the dense features of DINOv3~\cite{simeoni2025dinov3}. Prior work has widely used DINO features~\cite{caron2021emerging,oquab2024dinov2,simeoni2025dinov3} for segmentation~\cite{hamilton2022stego,amir2022deep,wang2023cutler}, and depth and normal estimation~\cite{yang2024depthv2,wang2025moge,ye2024stablenormal}, which shows that they contain the semantic and 3D cues that raw colors miss.

\begin{figure*}[t]
\centering
\input{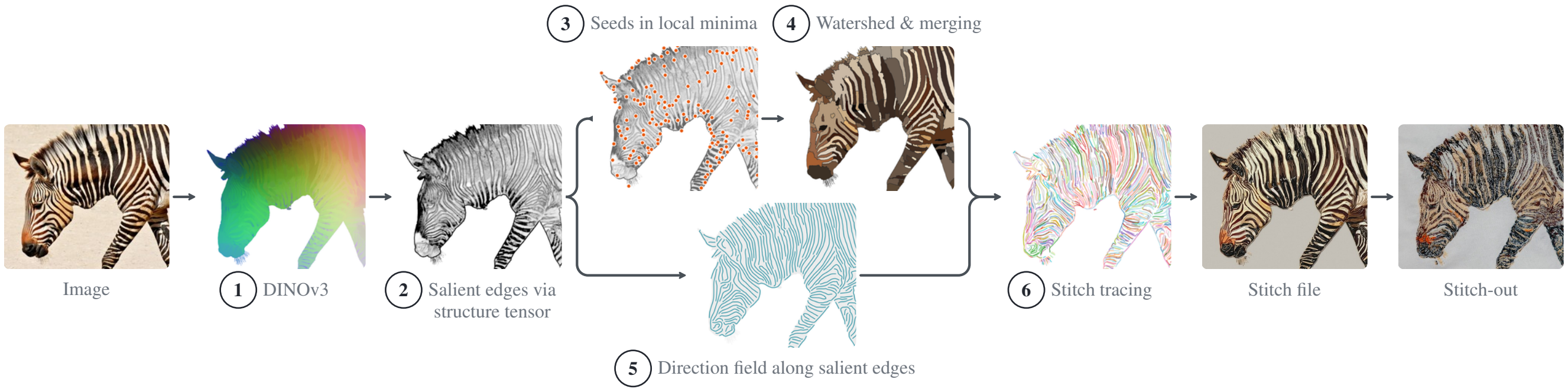}
\caption{The EmbroiderAnything pipeline on a zebra image, with the steps of \cref{sec:method} numbered. For legibility, step~3 shows only one seed per final segment, and step~6 shows every fourth stitch row, with each route drawn in its own color.}
\label{fig:overview}
\end{figure*}

To extract both the segmentation and the direction field, we compute a structure tensor~\cite{dizenzo1986note} of local spatial changes in DINOv3 features. After smoothing, the square root of its largest eigenvalue defines an edge-strength topography for watershed segmentation, while its minor eigenvector defines the stitch direction field (\cref{fig:overview}). Without encoding the rules explicitly, our outputs show orientations consistent with the manual's examples for the tiger and water (\cref{fig:shen}).

With a single parameter configuration selected via a user study, our method generates complete patterns across all 988 test images of UHRSD~\cite{xie2022pyramid}. We compare against standard baselines for the segmentation and the direction field and fabricate seven patterns on a home embroidery machine. Because the method is training-free and uses pretrained DINOv3, AnyUp, and Depth Anything~V2 for inference only, it requires no training data and applies to any image without per-image tuning. 

In summary, we contribute:
\begin{itemize}
  \item A shared structure tensor of DINOv3 features, complemented by image colors, whose edge strength guides watershed segmentation and whose minor eigenvector after smoothing defines stitch direction.
  \item Fabrication-aware refinements, including depth-based border ownership at occlusions, ridge threads for thin structures, and a controllable machine-time budget.
  \item Evaluation on all 988 UHRSD test images, baseline comparisons, a user study, and embroidered results (stitch-outs).
\end{itemize}
\section{Related Work}
\label{sec:related}

\paragraph{Embroidery digitizing.}
Commercial software digitizes images automatically by reducing them to a few colors and filling each region with a default stitch type and angle, which works best for artwork with few colors and sharp edges~\cite{goldman2004patent,wilcom_autodigitizing,wilcom_photo}. Research on embroidery has mostly addressed its appearance through thread rendering~\cite{chen2012embroidery}, stitch synthesis~\cite{guan2021texture,ma2022randomneedle}, and generative models~\cite{hu2025msembgan,ma2025emolora}, and outputs images rather than stitch files. Closest to our work, Zhenyuan~\etal~\cite{zhenyuan2023embroidery} trace streamlines along a direction field and blend two threads per segment, but require a hand-drawn segmentation and directions for every image. We instead compute both from the image and thus automate the full pipeline from the input image to the stitch file.

\paragraph{Segments and directions from images.}
Graph-based segmentation and superpixels~\cite{felzenszwalb2004efficient,achanta2012slic} group pixels by color, and stroke-based rendering~\cite{hertzmann1998painterly,kang2007coherent} orients strokes along smoothed image gradients. Because both rely on color differences alone, they lack the semantic cues that separate two objects of similar color, such as the white paper bunny in front of a white dog in \cref{fig:luminance-bunny}. On the other hand, segmentation models such as SAM~3~\cite{carion2025sam3} capture these semantic cues, but a mask carries no information inside an object, such as the direction of fur or wood grain, which the stitches should follow. We therefore combine image colors with DINOv3 features in one structure tensor.

\paragraph{Self-supervised dense features.}
DINO~\cite{caron2021emerging} showed that self-supervised vision transformers learn object structure without labels. DINOv2~\cite{oquab2024dinov2} and DINOv3~\cite{simeoni2025dinov3} scale this training and improve the dense patch features, which upsamplers such as AnyUp~\cite{wimmer2025anyup} bring to pixel resolution. These features are typically used through pairwise affinities, for unsupervised segmentation~\cite{melas2022deep,hamilton2022stego} or as a structure descriptor~\cite{tumanyan2022splicing}. We instead measure their spatial change with the multichannel structure tensor~\cite{dizenzo1986note}, which yields both segment boundaries and stitch directions.

\section{Method}
\label{sec:method}

Our method takes an image as input and outputs a machine-ready stitch file. Stitch generation relies on two intermediate representations: a region segmentation of the object, in which each segment is sewn with one pair of threads, and a stitch direction field. Rather than requiring a designer to draw both by hand, we derive them automatically from dense DINOv3 features. First, we extract pixel-level features and locate the salient edges of the image (\cref{sec:tensor}). Next, we compute a segmentation whose boundaries lie along these edges (\cref{sec:regions}) and a direction field aligned with them (\cref{sec:direction}). Finally, a sewing stage converts the segmentation and direction field into stitch trajectories under the physical constraints of the machine (\cref{sec:sewing}).

\subsection{Features and salient edges}
\label{sec:tensor}
To guide segment boundaries and stitch directions with salient edges, we detect these edges in DINOv3 ViT-B/16~\cite{simeoni2025dinov3} features, which capture semantic and 3D cues absent from raw pixel colors (\stepnum{1} in \cref{fig:overview}). Its patch tokens have a low spatial resolution, one token per $16\times16$ pixels, so we upsample them to the pixel grid with AnyUp~\cite{wimmer2025anyup}, and normalize the feature vector $\mathbf{f}(x)\in\mathbb{R}^{768}$ at each pixel to unit length.

To locate salient edges, we measure local spatial variation using the multichannel structure tensor~\cite{dizenzo1986note} summed over all 768 feature channels $f_c$:
\begin{equation}
  \label{eq:tensor}
  J(x) = \sum_{c=1}^{768} \nabla f_c(x)\, \nabla f_c(x)^{\top}
\end{equation}
At each pixel, $J(x)$ forms a $2\times 2$ matrix with eigenvalues $\lambda_1 \ge \lambda_2$ and corresponding eigenvectors $\mathbf{e}_1$ and $\mathbf{e}_2$. For a single channel, $\sqrt{\lambda_1} = \|\nabla f\|$ reduces to the standard gradient magnitude estimated by a Sobel filter. Across multiple channels, however, gradients cannot simply be averaged, as opposing gradients across channels can cause the vectors to cancel out. Summing the outer products $\nabla f_c \nabla f_c^{\top}$ eliminates this sign ambiguity and ensures that $\mathbf{e}_1$ points in the direction of maximum feature change while $\mathbf{e}_2$ aligns with the edge along the direction of minimum change~\cite{dizenzo1986note}.

We convert $J$ into a smooth scalar field by convolving it with a Gaussian of scale $\sigma_r$ and define the edge strength $s(x) = \sqrt{\lambda_1((G_{\sigma_r} * J)(x))}$, which forms a \emph{topography} of flat basins separated by sharp ridges (\stepnum{2} in \cref{fig:overview}).

\subsection{Segmentation}
\label{sec:regions}
\begin{figure*}[t]
\centering
\definecolor{lumok}{HTML}{009E73}%
\definecolor{lumbad}{HTML}{D55E00}%
\newlength{\lumw}\setlength{\lumw}{\dimexpr(\textwidth-18pt)/7\relax}%
\tikzset{lumring/.style={line width=0.9pt, preaction={draw=white, line width=2.1pt}},
  lumlook/.style={black, line width=0.5pt, preaction={draw=white, line width=1.2pt}}}
\newcommand{\lumyes}{\tikz[baseline=-0.6ex]{\fill[lumok] (0,0) circle (0.58em);
  \draw[white, line width=0.9pt, line cap=round, line join=round] (-0.28em,0.01em) -- (-0.07em,-0.21em) -- (0.29em,0.2em);}}
\newcommand{\lumno}{\tikz[baseline=-0.6ex]{\fill[lumbad] (0,0) circle (0.58em);
  \draw[white, line width=0.9pt, line cap=round] (-0.2em,-0.2em) -- (0.2em,0.2em) (-0.2em,0.2em) -- (0.2em,-0.2em);}}
\newcommand{\lumpanel}[3]{\begin{tikzpicture}[baseline=(im.south)]
    \node[inner sep=0pt, anchor=south west] (im) at (0,0) {\includegraphics[width=\lumw]{#1}};
    \begin{scope}[x={(im.south east)}, y={(im.north west)}]\draw[#2] #3;\end{scope}
  \end{tikzpicture}}
\newcommand{\bunnyring}{[rotate around={124.9:(0.6,0.349)}] (0.6,0.349) ellipse [x radius=0.314, y radius=0.13]}
\newcommand{\knitring}{[rotate around={25:(0.21,0.8)}] (0.21,0.8) ellipse [x radius=0.19, y radius=0.12]}
\newcommand{\lumverdict}[2]{\scriptsize #1\,#2}
\setlength{\tabcolsep}{0pt}\renewcommand{\arraystretch}{0.6}
\newcommand{\lumhead}[1]{\multicolumn{2}{c}{\footnotesize #1}}
\newcommand{\lumsub}{\scriptsize edges & \scriptsize stitches}
\begin{tabular}{@{}c@{\hspace{4pt}}c@{\hspace{1pt}}c@{\hspace{4pt}}c@{\hspace{1pt}}c@{\hspace{4pt}}c@{\hspace{1pt}}c@{}}
\footnotesize image & \lumhead{DINOv3 only} & \lumhead{colors only} & \lumhead{\textbf{both (ours)}}\\[1pt]
 & \lumsub & \lumsub & \lumsub\\[2pt]
\lumpanel{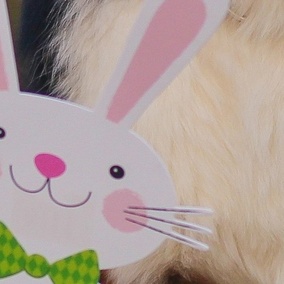}{lumlook}{\bunnyring} &
\lumpanel{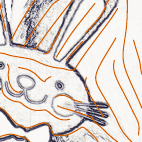}{lumlook}{\bunnyring} & \lumpanel{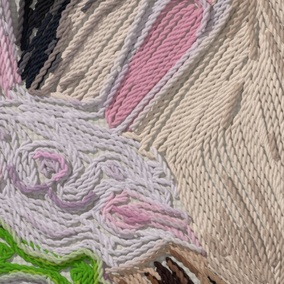}{lumring, lumok}{\bunnyring} &
\lumpanel{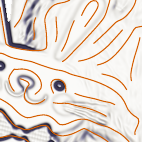}{lumlook}{\bunnyring} & \lumpanel{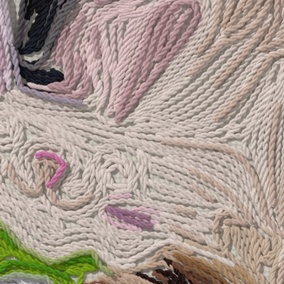}{lumring, lumbad}{\bunnyring} &
\lumpanel{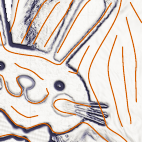}{lumlook}{\bunnyring} & \lumpanel{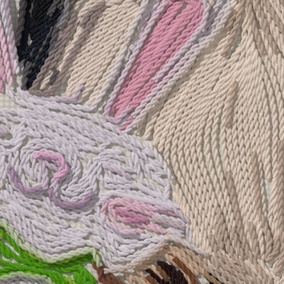}{lumring, lumok}{\bunnyring}\\
\phantomsubcaption\label{fig:luminance-bunny}\scriptsize(a) \itshape white on white & \multicolumn{2}{c}{\lumverdict{\lumyes}{outline kept}} & \multicolumn{2}{c}{\lumverdict{\lumno}{outline lost}} & \multicolumn{2}{c}{\lumverdict{\lumyes}{outline kept}}\\[3pt]
\lumpanel{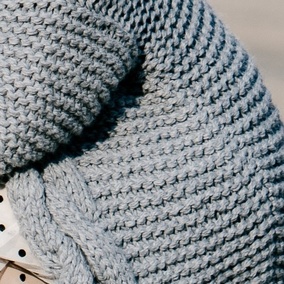}{lumlook}{\knitring} &
\lumpanel{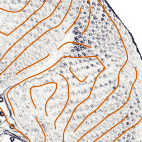}{lumlook}{\knitring} & \lumpanel{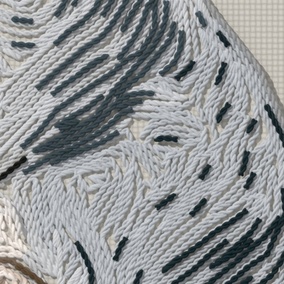}{lumring, lumbad}{\knitring} &
\lumpanel{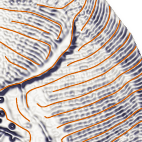}{lumlook}{\knitring} & \lumpanel{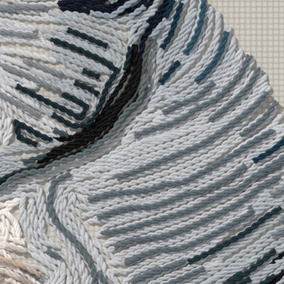}{lumring, lumok}{\knitring} &
\lumpanel{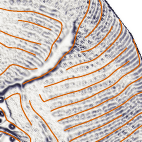}{lumlook}{\knitring} & \lumpanel{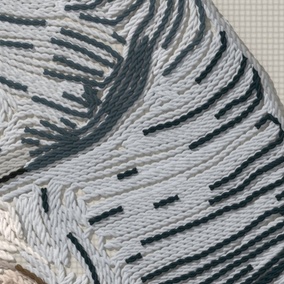}{lumring, lumok}{\knitring}\\
\phantomsubcaption\label{fig:luminance-knit}\scriptsize(b) \itshape knit texture & \multicolumn{2}{c}{\lumverdict{\lumno}{ignores knit}} & \multicolumn{2}{c}{\lumverdict{\lumyes}{follows knit}} & \multicolumn{2}{c}{\lumverdict{\lumyes}{follows knit}}
\end{tabular}
\caption{Patterns computed from DINOv3 features, from image colors, or from both (ours), in 15\,mm crops of (a) a white paper bunny in front of a white dog and (b) a knitted cardigan. Edges: the edge strength before smoothing (dark: high), with streamlines of the stitch direction. Labels refer to the ringed area.}
\label{fig:luminance}
\end{figure*}

To align segmentation boundaries with salient edges, we flood the topography via a watershed transform seeded at every local minimum~\cite{vincent1991watersheds} (\stepnum{3}, \cref{fig:step-watershed}). Although seeding every minimum intentionally over-segments the object into several thousand atomic segments, sparser seeding risks missing small yet salient structures such as an animal's eyes, since a local minimum alone does not indicate the perceptual importance of its basin. Once the segments exist, however, their importance can be judged from the edges along their boundaries and from how much their features differ from those of their neighbors. We therefore reduce the number of segments in two merging steps.

In the first stage, we construct an adjacency graph over the initial segments and assign each shared boundary $(u,v)$ the weight $\bar{s}_{uv}\,(1 - \langle \bar{\mathbf{f}}_u, \bar{\mathbf{f}}_v \rangle)$, where $\bar{s}_{uv}$ is the mean edge strength along the boundary and $1 - \langle \bar{\mathbf{f}}_u, \bar{\mathbf{f}}_v \rangle$ is the cosine distance between the unit-normalized mean features of the two segments. A boundary thus incurs a low merge cost when both its edge response and cross-boundary feature contrast are weak, as at a single hair lying across fur. Following Felzenszwalb and Huttenlocher~\cite{felzenszwalb2004efficient}, we greedily merge adjacent segments across the lowest-weight boundaries (\stepnum{4} in \cref{fig:overview}) until $K$ segments remain ($K=162$, which the second stage reduces to a median of 121).

The second stage consolidates smooth color gradients that can be fabricated with a single thread pair. Following Zhenyuan~\etal~\cite{zhenyuan2023embroidery}, each segment is sewn with two interleaved threads: through the spacing of its rows, a top thread of color $\mathbf{c}_{\fg}$ covers a spatially varying fraction $d(x) \in [0,1]$ of a carpet thread of color $\mathbf{c}_{\bg}$, producing the linear blend $d(x)\,\mathbf{c}_{\fg}+(1-d(x))\,\mathbf{c}_{\bg}$. Retaining a fixed budget of $K$ segments often partitions a smooth color gradient into narrow bands, even though a single thread pair can reproduce the entire gradient by varying $d(x)$ continuously. We therefore greedily merge adjacent segments whenever a single two-thread blend fits their combined pixel colors within a mean error of $\tau_c$ (\DE, CIE76) while the mean edge strength $\bar{s}_{uv}$ along their boundary stays below a fixed threshold. This blend merge unifies smooth gradients into single segments while preserving the segment boundaries at salient edges and at sharp color transitions.

\subsection{Direction field}
\label{sec:direction}
\begin{figure*}[t]%
  \begin{minipage}[t]{\dimexpr(\textwidth-\columnsep)/2\relax}\vspace{0pt}\input{figures/ownership}\end{minipage}\hfill
  \begin{minipage}[t]{\dimexpr(\textwidth-\columnsep)/2\relax}\vspace{0pt}\input{figures/step_watershed}\end{minipage}\end{figure*}

Because embroidery fills a region with visible rows of thread, their orientation conveys the surface structure of each part. We define the stitch direction $\theta(x) \in [0, \pi)$ (\stepnum{5} in \cref{fig:overview}) as the angle of the eigenvector associated with the smaller eigenvalue of $G_{\sigma_d} * J$. This direction of least local feature change approximates the tangent where a dominant edge is present (\cref{fig:luminance}). Smoothing propagates the orientation of surrounding ridges into weakly structured regions where the tensor alone provides little directional guidance.

We refine this direction field to recover fine surface texture and handle occlusion boundaries. First, because DINO features miss fine color and texture cues~\cite{wagner2025ohadino,jian2026candle}, we combine $J$ with the structure tensor of the image's RGB luminance. We normalize both tensors by their 99th percentiles and sum them before smoothing. Where DINOv3 features remain flat despite fine visual detail, such as the knit of a cardigan, this luminance term steers the stitches along the surface texture (\cref{fig:luminance-knit}). Second, we use depth to determine border ownership at occlusions, where the stitches of a farther part should run straight into the occluding boundary rather than bending parallel to it. Using relative depth from Depth Anything V2~\cite{yang2024depthv2}, wherever two adjacent segments (\cref{sec:regions}) differ in depth by more than a fixed fraction of the object's depth range, we assign their boundary to the closer segment and set the tensor of the farther segment to zero along the boundary before smoothing (\cref{fig:ownership}).

\subsection{Stitch generation}
\label{sec:sewing}

Finally, three stages convert the segmentation and direction field into physical stitches (\stepnum{6} in \cref{fig:overview}):
\begin{itemize}
  \item \textbf{Global streamline tracing:} To prevent stitch rows from terminating at every region boundary, we trace streamlines of $\theta$~\cite{jobard1997evenly} across the entire object, evenly spaced for the carpet and $w/d(x)$ apart for the top layer, where $w$ denotes the thread width, so that the top thread covers the fraction $d(x)$. Each row is split into strokes only where the underlying segment changes thread color.
  \item \textbf{Chaining, pruning, and machine-time budget:} Because the machine sews one color after another and thread cuts account for a median 72\% of machine time, for each thread color we chain strokes into a few long routes via short stitch-aligned hops and maximum-weight matching~\cite{galil1986efficient}, backtracking along already sewn rows when no valid hop exists. We then prune strokes shorter than 5\,mm that negligibly affect local tone or coverage, and support a controllable machine-time budget that trades detail for speed by allowing longer hops, coarser merging (raising $\tau_c$ and lowering $K$), and, at its tightest setting, a longer minimum stitch.
  \item \textbf{Ridge threads:} Structures narrower than a thread, such as whiskers or fine highlights, form topographic ridges that the watershed places on segment boundaries, leaving them unsewn or broken by region fills. We skeletonize ridges whose local contrast exceeds $\tau_r$, together with thin strips of the object that no fill reaches, and sew each branch longer than 1.5\,mm on top of the fill as one continuous stroke in the underlying image color.
\end{itemize}
Each stage, including the graph-merge criterion, the selection of $K$, and the physical sewing rules, is described in detail in \suppref*{sec:supp-method}.

\section{Experiments}
\label{sec:experiments}

\subsection{Experimental setup}
\label{sec:exp-setup}

\paragraph{Dataset.} We evaluate on the 988 test images of UHRSD~\cite{xie2022pyramid}, whose salient objects span animals, plants, food, vehicles, buildings, everyday items, and people, using the dataset's object masks. To avoid tuning on our evaluation set, we reserve 134 images for parameter selection, randomly sample 100 held-out images from the remaining 854 for quantitative ablations and comparisons, and evaluate our final pipeline across all 988 images. Unless stated otherwise, the metrics below are reported on this held-out set of 100 test images.

\paragraph{Implementation details.} All patterns use a single fixed parameter configuration without per-image tuning and measure 99\,mm along their longer side unless stated otherwise. On a single Quadro RTX 6000 GPU and 48 CPU threads, generating a stitch file from an input image takes a median of 2\,min (max 4.9\,min), comprising 14\,s for DINOv3 feature extraction, 41\,s for the direction field, 26\,s for segmentation, and 32\,s for stitch generation. To visualize patterns prior to fabrication, we path-trace the stitches in Mitsuba~3~\cite{jakob2022mitsuba3}, modeling each thread as two twisted plies using the hair scattering model of Chiang~\etal~\cite{chiang2016practical} plus a diffuse lobe.

\paragraph{Metrics.} From the exported stitch files, we compute three fabrication metrics: machine time (excluding spool changes), number of thread cuts, and coverage, defined as the fraction of the object covered by thread. To measure visual fidelity, we report LPIPS~\cite{zhang2018unreasonable} and median \DE{} (CIE76) between the input image and a flat rasterization of the stitches, blurring both at twice the thread width.

\subsection{Ablations and parameter selection}
\label{sec:exp-userstudy}

\begin{table}
  \centering
  \caption{Stage ablations on the 100 test images. Top: medians of our full pipeline. Below: median per-image change from adding each stage to the pipeline without it, in percent (coverage in percentage points). Time is the machine time, coverage the fraction of the object covered by thread, and LPIPS is measured between the stitches and the input image.}
  \label{tab:stages}
  \footnotesize
  \setlength{\tabcolsep}{2.5pt}
  \begin{tabular}{@{}lrrrrr@{}}
    \toprule
    & segments & time & cuts & coverage & LPIPS \\
    \midrule
    ours                             & 121 & 62\,min & 215 & 98.5\% & 0.050 \\
    \midrule
    \multicolumn{6}{@{}l}{\emph{stage added}} \\
    blend merge                      & $-$25 & $-$8 & $-$10 & $+$0.2 & $+$2 \\
    ridge threads                    & 0 & 0 & $-$2 & $+$0.2 & $-$2 \\
    border ownership                 & 0 & $+$3 & $+$4 & 0.0 & $-$1 \\
    chaining and pruning             & 0 & $-$13 & $-$16 & $-$0.1 & $-$1 \\
    \bottomrule
  \end{tabular}
\end{table}

Because discrete threads cannot reproduce an image pixel by pixel, small shifts in image-space metrics do not reliably reflect perceived quality, so we configure our six main pipeline settings via a human-preference study. These settings comprise the DINOv3 input resolution, the direction smoothing scale $\sigma_d$ and border ownership (\cref{sec:direction}), the blend-merge tolerance $\tau_c$ (\cref{sec:regions}), and the ridge-thread contrast threshold $\tau_r$ together with stroke chaining and pruning (\cref{sec:sewing}). 

\begin{figure}[t]
\centering
\includegraphics[width=\linewidth]{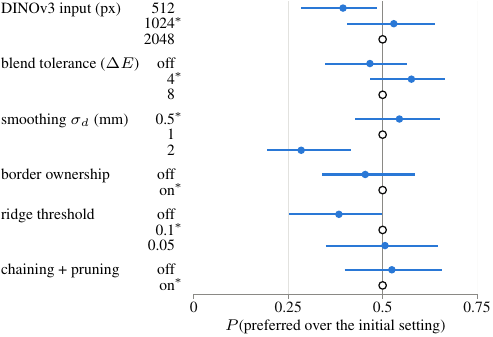}
\caption{Fitted probability from a Bradley--Terry model that a pattern is preferred over the same pattern with one setting at its initial value (open circles), with 95\% intervals. $^*$: selected level.}
\label{fig:userstudy}
\end{figure}

\begin{figure}[t]
\centering
\includegraphics[width=\linewidth]{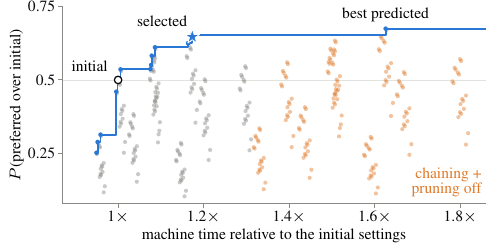}\\[3pt]
\setlength{\tabcolsep}{0pt}\renewcommand{\arraystretch}{0.8}%
\begin{tabular}{@{}c@{\hspace{0.02\linewidth}}c@{\hspace{0.02\linewidth}}c@{}}
\includegraphics[width=0.32\linewidth]{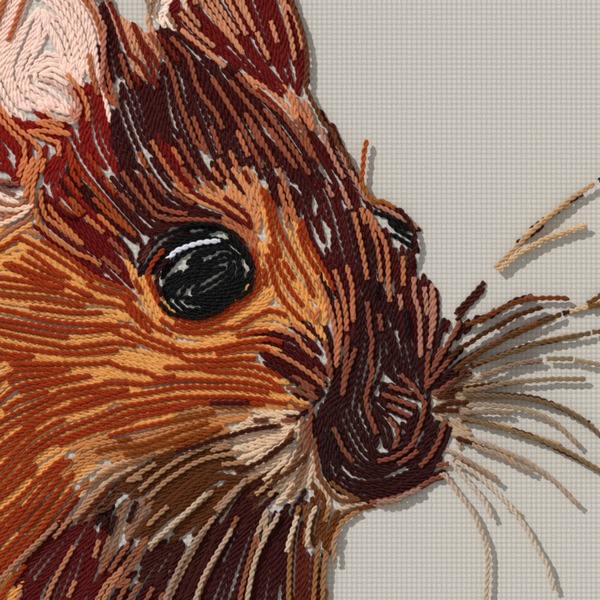} & \includegraphics[width=0.32\linewidth]{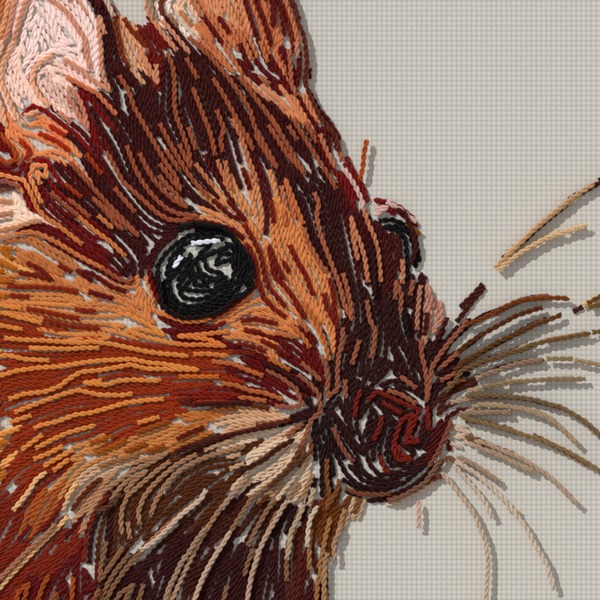} &
\includegraphics[width=0.32\linewidth]{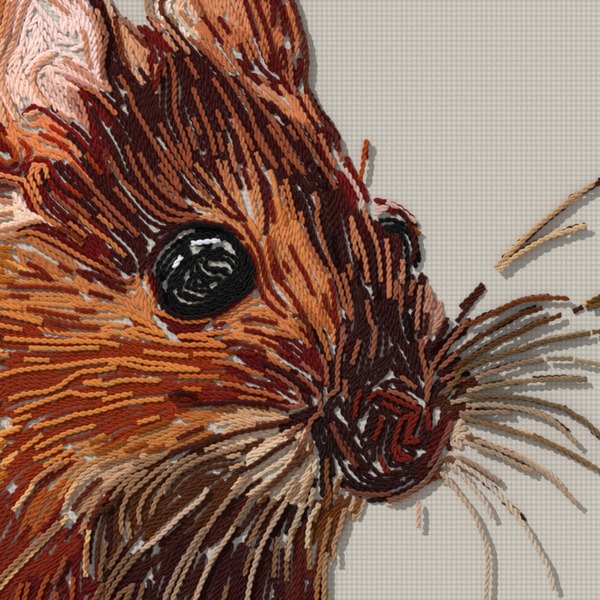}\\[1pt]
\scriptsize initial, 94\,min & \scriptsize selected, 127\,min & \scriptsize best predicted, 156\,min
\end{tabular}
\caption{Predicted preference against machine time, relative to the initial settings (open circle), for all setting combinations of the user study, with the estimated Pareto front in blue. Bottom: 36\,mm crops of the patterns at three of these combinations.}
\label{fig:front}
\end{figure}

Across the 134 parameter-selection images, we generated 2,319 patterns spanning combinations of the settings and showed participants an input image alongside path-traced renderings of two patterns on a public web page, asking them to choose the better one or answer ``same''. Because paired patterns differ in at least two parameters (four in the median), each of the 1,427 responses from 28 anonymous participants (19\% ``same'') informs multiple parameters at once. Following Davidson~\cite{davidson1970extending}, we fit an additive Bradley--Terry model with ties, which separates their individual effects and predicts 74\% of decisive choices in leave-one-session-out cross-validation. 
The responses also show where LPIPS can and cannot stand in for human perception: participants choose the lower-LPIPS pattern in 71\% of decisive comparisons when LPIPS differs by more than 30\%, but in only 54\% when it differs by less than 10\%. Further details on the user study, as well as the ablations over additional parameter values, are provided in \suppref*{sec:supp-userstudy}.

Comparing the user study (\cref{fig:userstudy}) with the stage metrics (\cref{tab:stages}) shows that participants prefer DINOv3 at 1024 over 512 pixels, a direction scale of 0.5 over 2\,mm, and patterns with ridge threads, and all three choices also lower LPIPS. For the blend merge, however, human preference and LPIPS disagree: participants favor merging despite a 2\% increase in LPIPS, while also saving 8\% in machine time. 
More broadly, accounting for machine time exposes a trade-off between maximizing human preference and keeping patterns practical to fabricate. For instance, the study does not resolve a preference for or against chaining and pruning, which cut machine time by 13\%. We therefore plot all combinations of these settings by predicted preference and machine time (\cref{fig:front}) and select a configuration near the estimated Pareto front. The highest predicted preference costs more machine time for a gain in preference that the study cannot resolve.

\subsection{Results}
\label{sec:exp-robustness}
\input{figures/gallery}

\begin{figure}[t]
\centering
\setlength{\tabcolsep}{1pt}
\newlength{\liuw}\setlength{\liuw}{0.27\columnwidth}\newlength{\liuth}
\newcommand{\liuthumbs}[1]{\sbox0{\includegraphics[width=\liuw]{liu_#1_liu}}\setlength{\liuth}{\dimexpr(\ht0-1.6pt)/2\relax}%
  {\setlength{\fboxsep}{0pt}\setlength{\fboxrule}{0.3pt}\vbox{\hbox{\fcolorbox{black!25}{white}{\includegraphics[height=\liuth]{liuin_#1_seg}}}%
  \kern1pt\hbox{\fcolorbox{black!25}{white}{\includegraphics[height=\liuth]{liuin_#1_dir}}}}}}
\newcommand{\liurow}[1]{\includegraphics[width=\liuw]{liu_#1_photo} & \includegraphics[width=\liuw]{liu_#1_ours} &
  \liuthumbs{#1} & \includegraphics[width=\liuw]{liu_#1_liu}}
\begin{tabular}{@{}cc@{\hspace{4pt}}c@{\hspace{0.5pt}}c@{}}
  \liurow{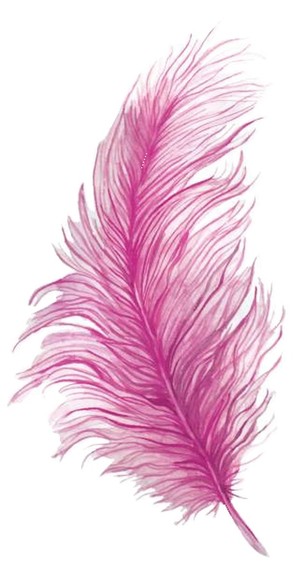} \\[1pt]
  \liurow{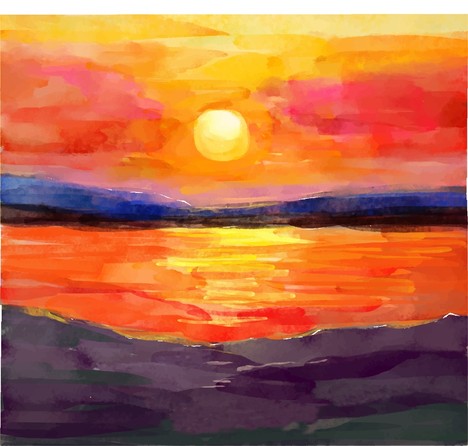} \\[-1pt]
  \footnotesize input image & \footnotesize ours & \makebox[0pt]{\footnotesize\begin{tabular}[t]{@{}c@{}}additional\\input\end{tabular}} &
  \footnotesize Zhenyuan~\etal
\end{tabular}
\caption{Qualitative comparison with Zhenyuan~\etal~\cite{zhenyuan2023embroidery}, whose method needs additional input drawn by hand: regions and direction strokes (small panels). Our method needs no additional input from the user.}
\label{fig:liu}
\end{figure}

\begin{figure*}[t]
\centering\footnotesize
\setlength{\tabcolsep}{0pt}
\newlength{\fabw}\setlength{\fabw}{\dimexpr(\textwidth-0.3cm-4pt)/6\relax}
\newcommand{\fabimg}[1]{\IfFileExists{figures/panels/fab/#1}{\includegraphics[width=\fabw,height=\fabw]{figures/panels/fab/#1}}%
  {{\setlength{\fboxsep}{0pt}\colorbox{black!8}{\begin{minipage}[b][\fabw][c]{\fabw}\centering\scriptsize\color{black!45}stitch-out\\photo\end{minipage}}}}}
\begin{tabular}{@{}c@{\hspace{1pt}}c@{\hspace{1pt}}c@{\hspace{0.3cm}}c@{\hspace{1pt}}c@{\hspace{1pt}}c@{}}
  input & rendering & stitch-out & input & rendering & stitch-out\\[1pt]
  \fabimg{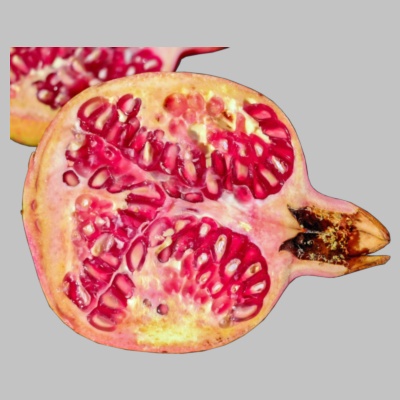} & \fabimg{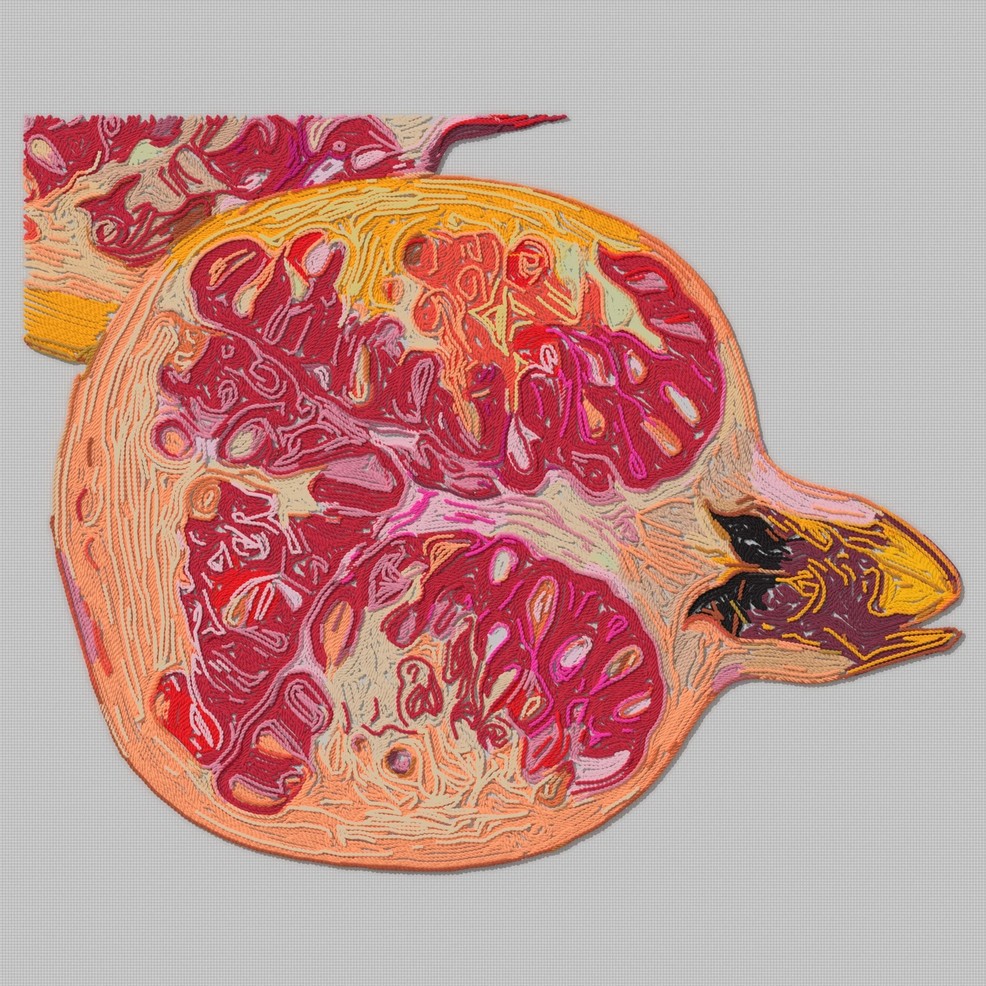} & \fabimg{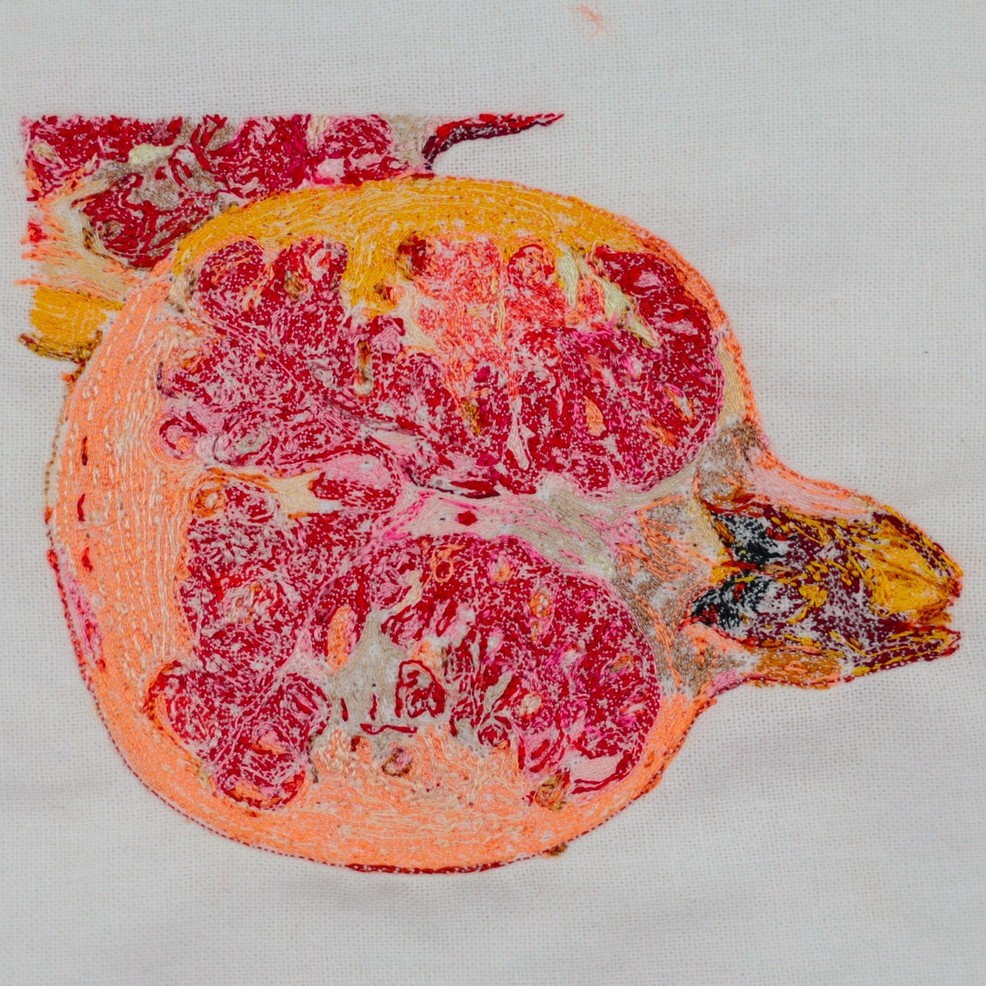} &
  \fabimg{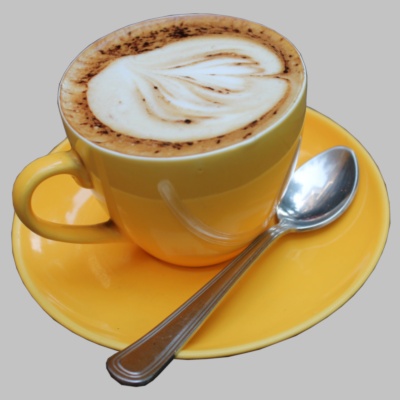} & \fabimg{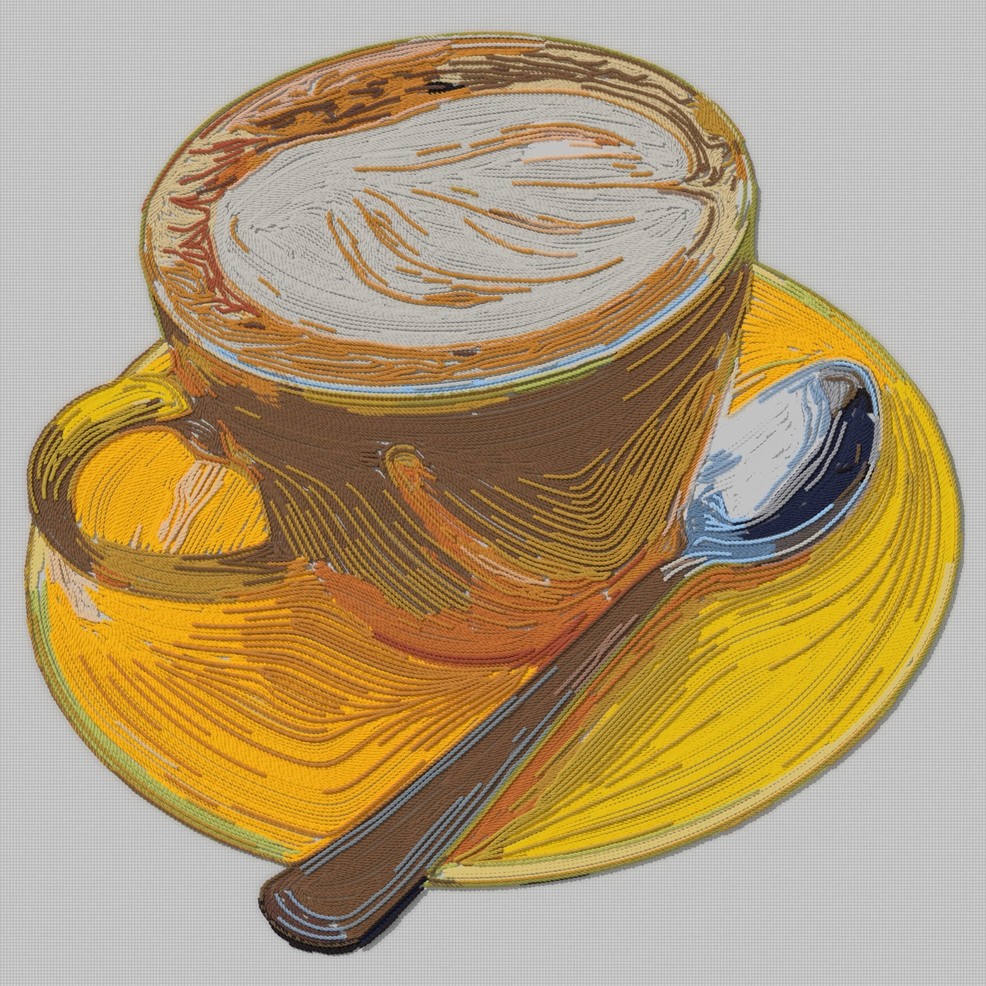} & \fabimg{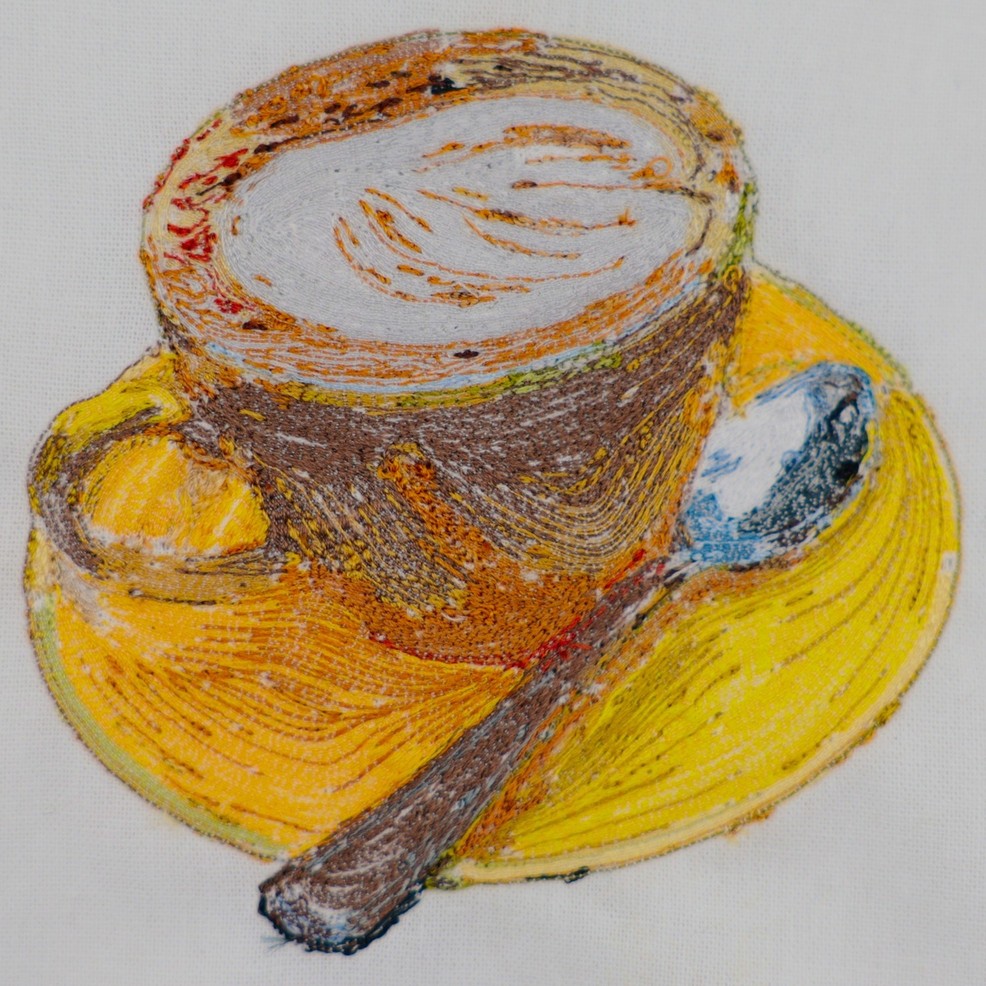}\\[1pt]
  \fabimg{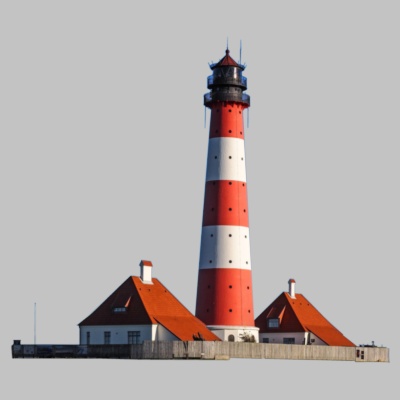} & \fabimg{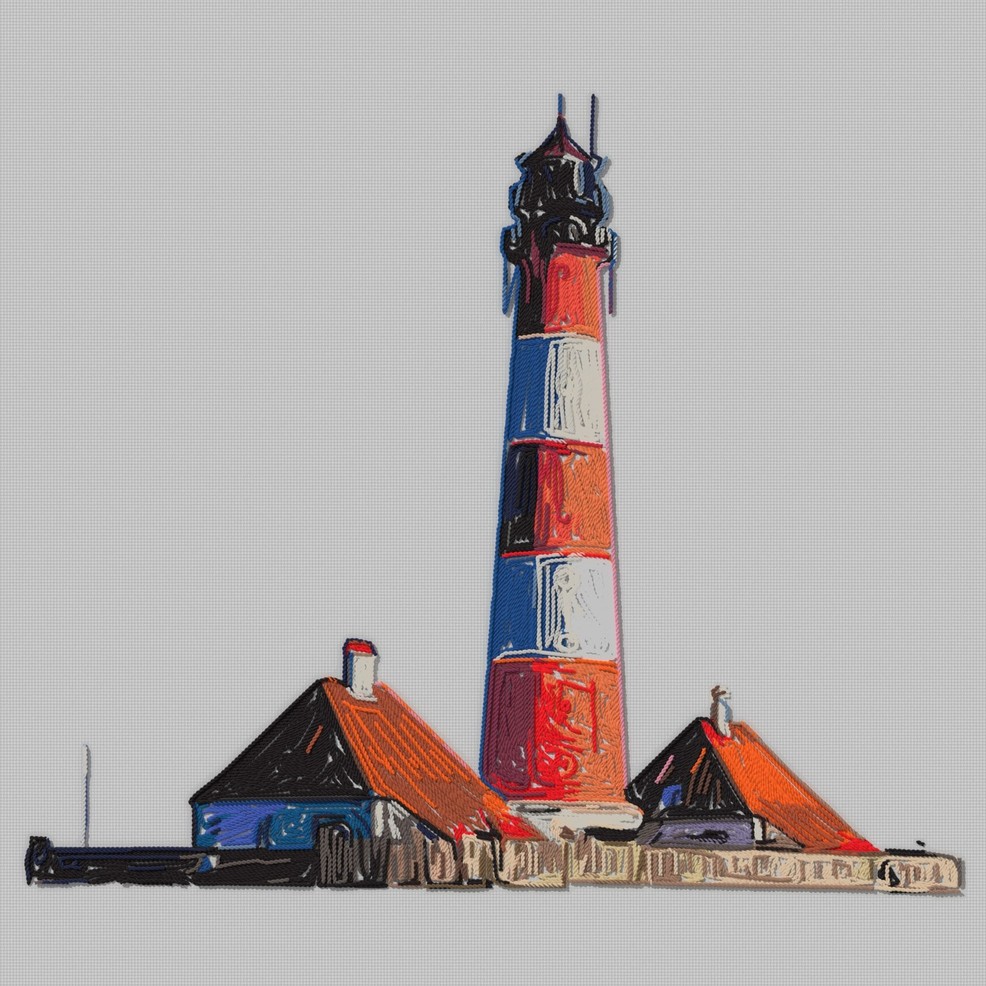} & \fabimg{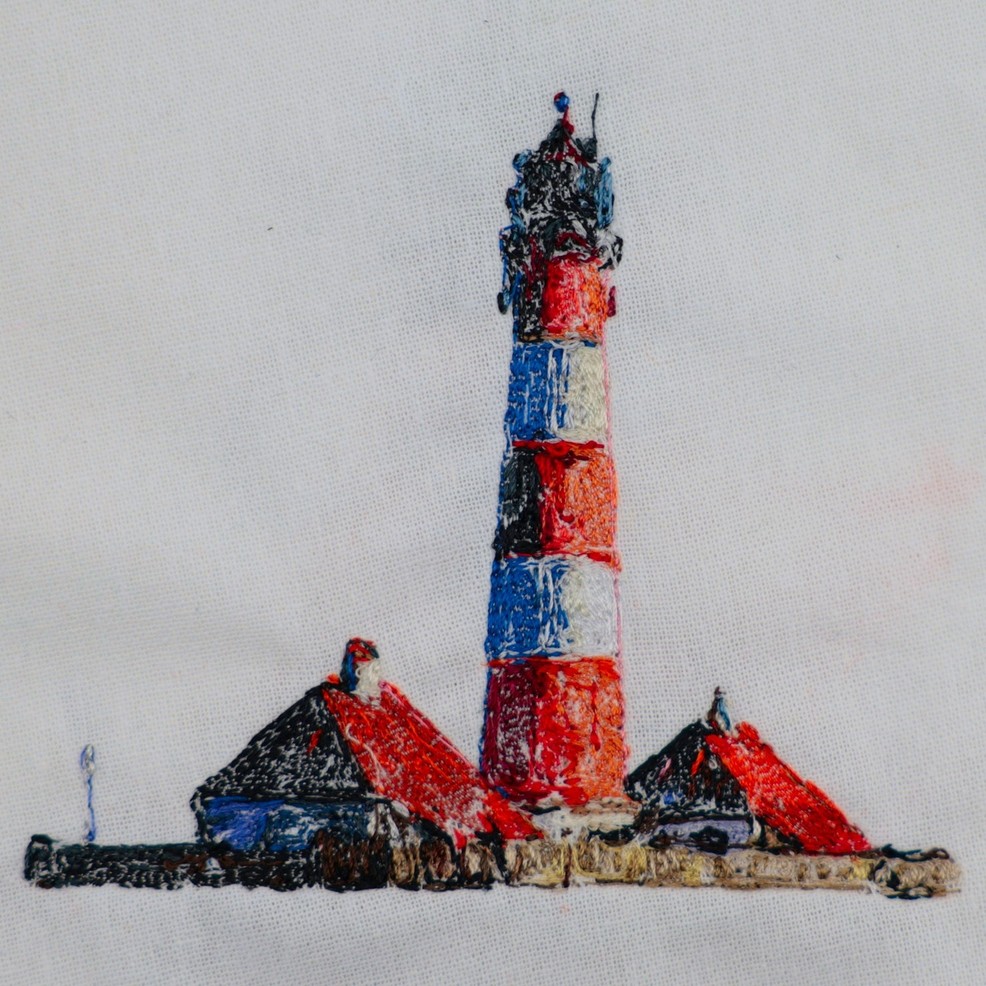} &
  \fabimg{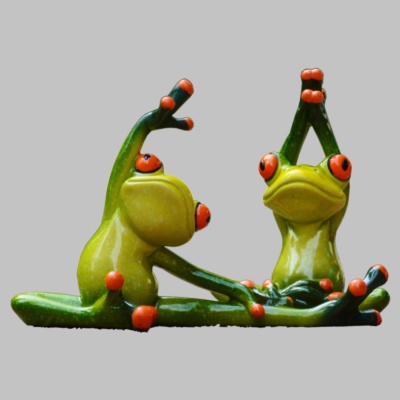} & \fabimg{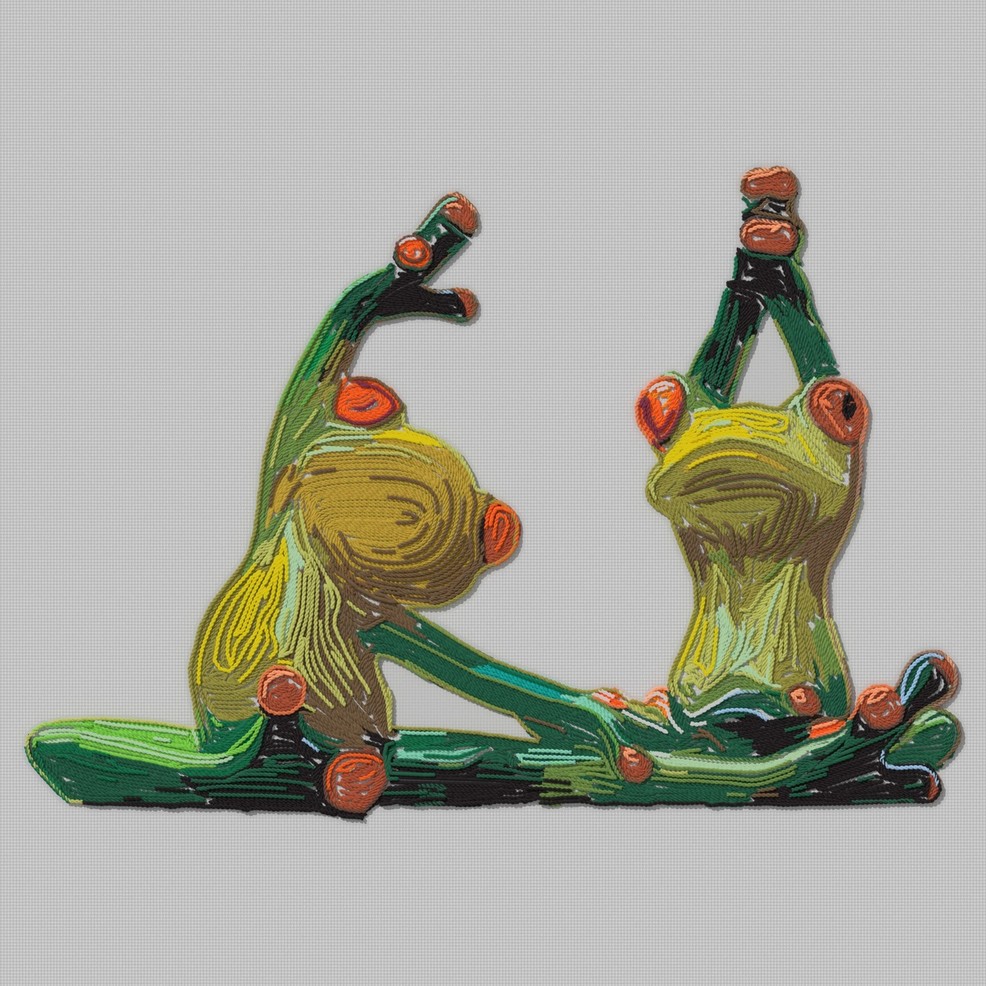} & \fabimg{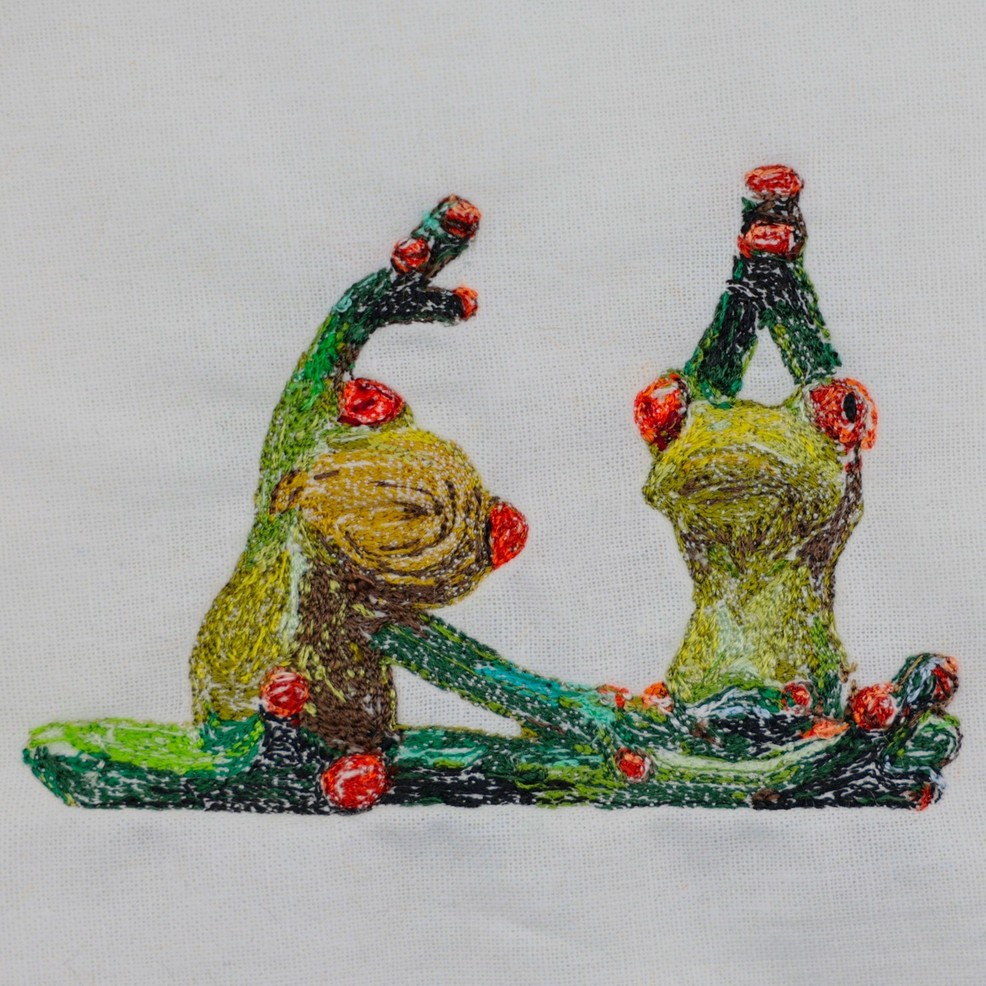}
\end{tabular}
\caption{Four patterns sewn on a home embroidery machine at 99\,mm, with threads from a kit of 96 spools. For each, the input image, a path-traced rendering of the sewn file, and a photograph of the stitch-out.}
\label{fig:fabrication}
\end{figure*}

With the parameter values from the user study, we digitize all 988 UHRSD images into complete embroidery patterns (\cref{fig:gallery}). Across diverse subjects and materials, a single fixed configuration captures fine surface structure without per-image tuning, reproducing the knitted texture of crochet toys, the grain of a wooden bucket, the hair of a highland cow, the feathers of a swan, and even legible text such as the number on a firefighter's helmet. On the 100 test images, the median pattern covers 98.5\% of the object (with every pattern covering at least 95\%), requires 215 thread cuts, and takes 62\,min to sew. Machine time grows with object complexity, from 0.8\,min for a signpost to 221\,min for a granite boulder with a bronze plaque, and with size, because the thread width stays fixed: the zebra takes 36\,min at 50\,mm and 188\,min at 140\,mm. Additional ablations over machine-time budgets are provided in \suppref*{sec:supp-gallery}.

We also compare against Zhenyuan~\etal~\cite{zhenyuan2023embroidery} on the five examples of the original work for which the hand-drawn inputs are available. We regenerate these designs with the released code and the original settings, and generate ours at the same size and with the same 0.4\,mm thread width, both in unconstrained colors (\cref{fig:liu}). While their method required manually placing 287 to 848 points to outline 3 to 16 regions plus 67 to 111 direction strokes per image, our pipeline computes both inputs automatically, extracting 33 to 151 segments and generating patterns with 39 to 69\% lower LPIPS. Because this finer segmentation partly accounts for a 3.1--6.1$\times$ higher machine time, we also merge our segments down to match the number of hand-drawn regions in each image (\suppref{fig:liu-all,tab:liu}). With this matched segment budget, our LPIPS averages 2.1\% higher than theirs, ranging from 38\% lower to 37\% higher across individual images. This small average reflects mixed outcomes and does not establish perceptual equivalence.

\subsection{Fabrication}
\label{sec:exp-fabrication}
\begin{figure}[t]
\centering\footnotesize
\setlength{\tabcolsep}{0pt}
\newlength{\sizew}\setlength{\sizew}{\dimexpr(\columnwidth-0.45cm-6pt)*90/300\relax}
\newlength{\sizeh}\setlength{\sizeh}{0.866\sizew}%
\newcommand{\sizeimg}[1]{\includegraphics[width=\sizew,height=\sizeh]{figures/panels/hoop/0966_#1}}
\newcommand{\sizecol}[1]{\begin{tabular}[t]{@{}c@{}}\sizeimg{#1mm_full}\\[1pt]\sizeimg{#1mm_photo}\\[1pt]#1\,mm\end{tabular}}
\newcommand{\sizerow}[1]{\rotatebox{90}{\makebox[\sizeh]{#1}}}
\begin{tabular}{@{}c@{\hspace{3pt}}c@{\hspace{3pt}}c@{\hspace{3pt}}c@{}}
  \begin{tabular}[t]{@{}c@{}}\sizerow{rendering}\\[1pt]\sizerow{stitch-out}\end{tabular} &
  \sizecol{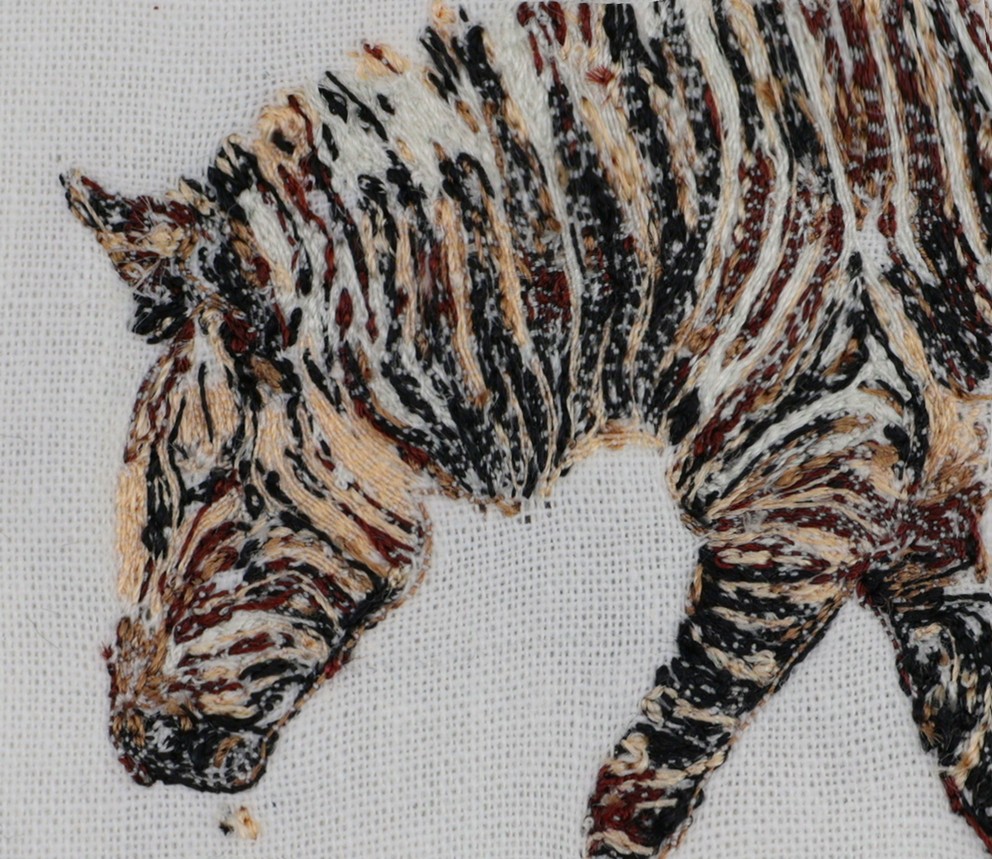} & \sizecol{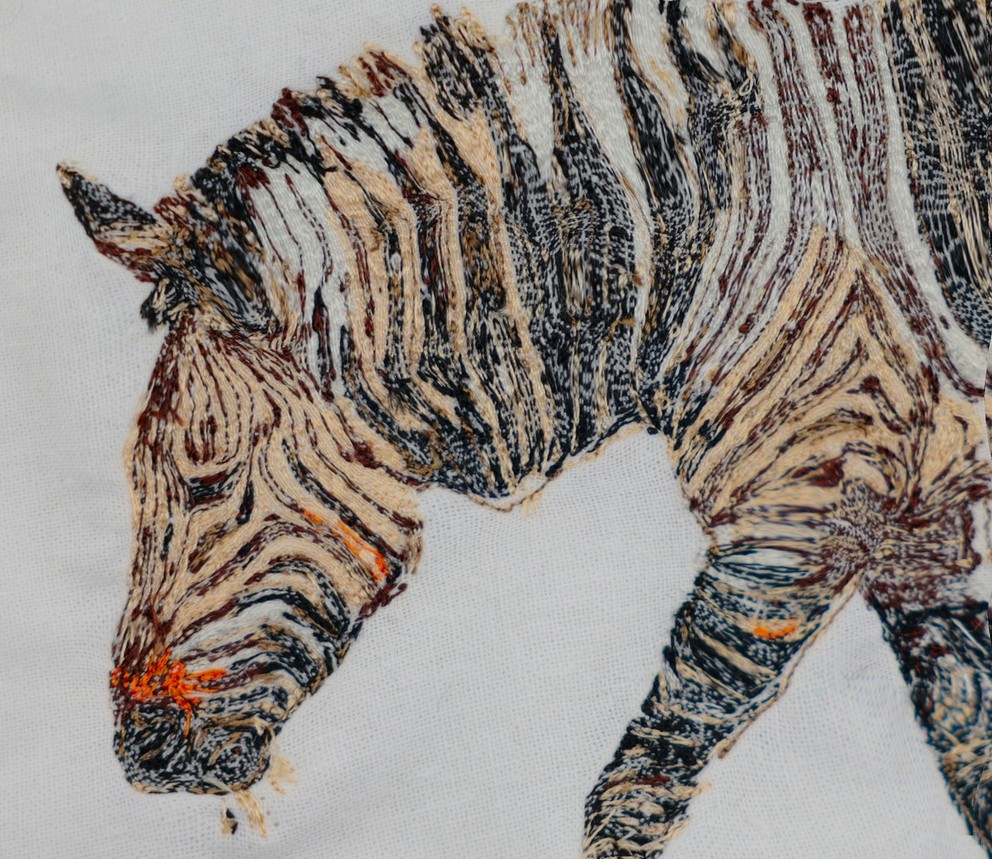} & \sizecol{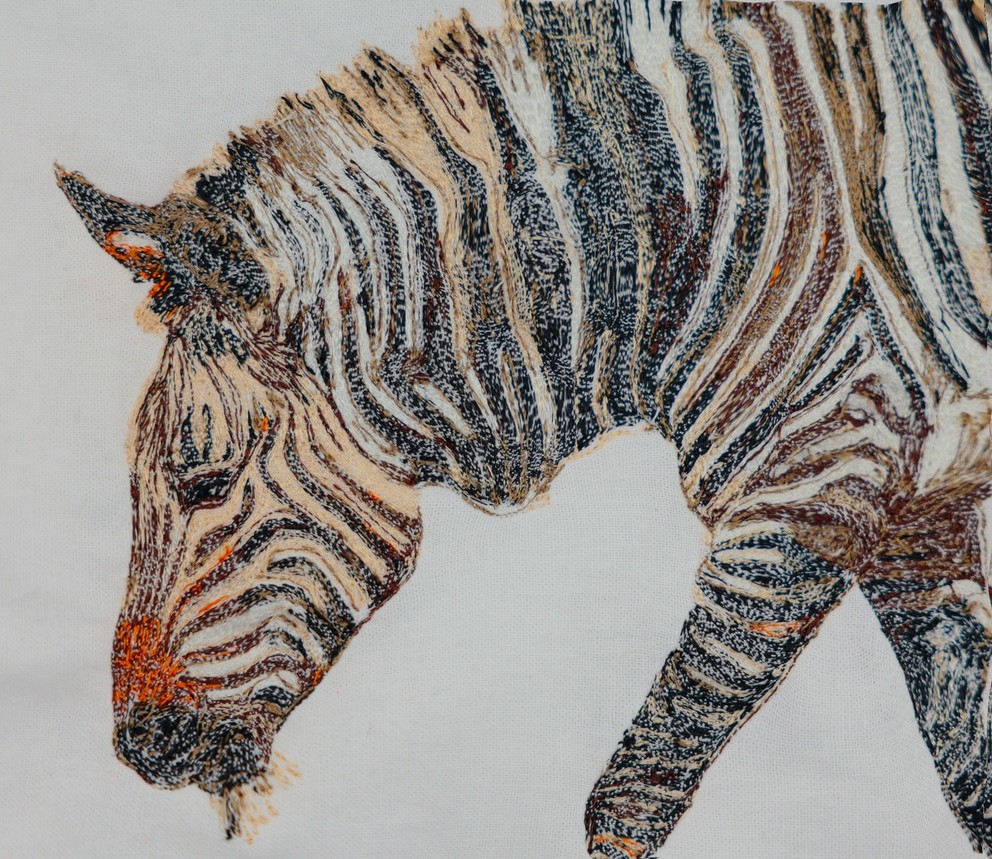}
\end{tabular}
\caption{The zebra pattern generated and sewn at three physical sizes, with the same thread width at each size.}
\label{fig:size}\vspace{-12pt}
\end{figure}

To test whether the patterns can be sewn in practice, we stitch them on a BERNINA B\,770\,QE\,PRO home sewing and embroidery machine. We use the 96 spools of a Mettler Poly Sheen kit, and every thread color of a pattern is replaced by its closest spool. The machine sews the carpet layer and then the top layer, each one color after another, so each spool is loaded at most twice. The four patterns shown in \cref{fig:fabrication} need 37 to 41 spool loads each, at most 21\,min for a skilled operator at 30\,s per load. \Cref{fig:size} shows the zebra sewn at three sizes. Because the thread width stays the same, the larger patterns sew each stripe with more rows. We use white bobbin thread, which is visible in places on the front and slightly changes the perceived colors relative to the renderings. Matching the bobbin thread to the needle-thread color could reduce this effect.

\subsection{Comparisons}
\label{sec:exp-alternatives}
\label{sec:exp-inputs}

\begin{table}
  \centering
  \caption{Replacing one input of our pipeline. Each row substitutes the DINOv3 features, the segmentation, or the direction field with the listed baseline and keeps all other stages. Median per-image change on the 100 test images relative to our full pipeline (\cref{tab:stages}, top row), in percent (coverage in percentage points).}
  \label{tab:inputs}
  \footnotesize
  \setlength{\tabcolsep}{2.5pt}
  \begin{tabular}{@{}lrrrrr@{}}
    \toprule
    input replaced by & segments & time & cuts & coverage & LPIPS \\
    \midrule
    CIELAB colors                    & +1 & +2 & +2 & 0.0 & +4 \\
    SLIC superpixels                 & $-$19 & +12 & +15 & $-$0.4 & +31 \\
    edge tangent flow                & 0 & +15 & +20 & $-$1.7 & +39 \\
    SAM~3 masks                      & $-$70 & $-$23 & $-$32 & +0.3 & +54 \\
    one angle per segment            & 0 & +27 & +60 & $-$1.2 & +34 \\
    \bottomrule
  \end{tabular}
\end{table}

To evaluate our DINOv3-based representations against standard baselines, we replace one input at a time while holding the rest of the pipeline fixed (\cref{tab:inputs}). 
We compare against common methods for segmentation (SAM~3 masks~\cite{carion2025sam3} and SLIC superpixels~\cite{achanta2012slic}) and for the direction field (edge tangent flow~\cite{kang2007coherent} and one stitch angle per segment), as well as CIELAB colors in place of DINOv3 features for both. The four segmentation and direction baselines raise LPIPS by 31 to 54\%. SAM~3 masks merge regions of different color, edge tangent flow follows noise on plain surfaces, where its direction turns ten times as much as ours, and a single angle ignores curved forms. The two direction baselines also take 15 and 27\% more machine time and need 20 and 60\% more thread cuts (\cref{tab:inputs}). In the user study, participants chose the lower-LPIPS pattern in 71\% of decisive comparisons where LPIPS differed by more than 30\% (\cref{sec:exp-userstudy}), but we did not ask them to compare these methods. CIELAB colors come close in the median ($+$4\%) but are worse by more than 10\% on 36 of the 100 images and better by as much on 11. On the white bunny, colors lose the outline while DINOv3 features preserve it (\cref{fig:luminance-bunny}). 
Qualitative examples of these baselines and of the segmentations from CIELAB colors and DINOv3 features appear in \suppref*{sec:supp-colors}.
\section{Conclusion}
\label{sec:conclusion}
We presented EmbroiderAnything, a pipeline that automatically converts images into machine-ready stitch files. From the structure tensor of DINOv3 features and image colors, we build a salient-edge topography whose ridges guide the stitch direction field and whose local minima seed a watershed segmentation. With a single parameter configuration chosen in a user study, our method generates complete patterns across all 988 UHRSD test images, and the resulting files can be sewn on a home embroidery machine. Dense foundation-model features thus provide the perceptual grouping and surface orientation that designers previously drew by hand, while our fabrication stage satisfies the physical constraints of the machine.

Our work also opens clear directions for future research. Although we explored differentiable, inverse stitch optimization, participants consistently rejected the resulting patterns in our user study (\suppref{sec:supp-ablations}), and while our pipeline can be used to optimize general-purpose spool kits (\suppref{sec:supp-palettes}), users sewing from a fixed small palette still face unnatural color shifts, such as a red telephone box that turns magenta (\suppref{sec:supp-failures}). Pixel-level metrics capture only part of how embroidery is perceived, which may contribute to both limitations. A perceptual loss for sewn thread could improve inverse stitch refinement and pattern-specific palette assignment. On large flat surfaces without edges to follow, stitch rows can break apart (\suppref{sec:supp-failures}). Finally, closing the appearance gap between path-traced previews and physical stitch-outs (\cref{fig:fabrication}) by calibrating thread tension and anisotropic sheen~\cite{sadeghi2013practical} would let stitch orientations convey 3D form as well as surface structure.
\section*{LLM Usage Statement}
We used Claude (Anthropic), via the Claude Code assistant, in three supporting roles. It wrote plotting and figure-layout code. It implemented and debugged parts of the code base and ran some experiments to the authors' specifications. It suggested edits to individual sentences and captions, which the authors revised. The authors checked all code, results, and text, and take full responsibility for the paper.

{\small\paragraph{Acknowledgments.} We thank the participants of our user study, among them Vera Balmer, Bjoern Kimpel, Sophia Kuhn, Yamini Patankar, Harish Ramachandran, David Schmid, Pengbin Tang, Kenji Tojo, and Yuhan Zhang.}
{
    \small
    \bibliographystyle{ieeenat_fullname}
    \bibliography{references}
}

\ifdefined\withsupplement\clearpage
\setcounter{page}{1}
\maketitlesupplementary
\appendix
\renewcommand{\thefigure}{S\arabic{figure}}\setcounter{figure}{0}
\renewcommand{\thetable}{S\arabic{table}}\setcounter{table}{0}
\renewcommand{\theequation}{S\arabic{equation}}\setcounter{equation}{0}

This supplement follows the structure of the main paper. \Cref{sec:supp-method} details each stage of the method. \Cref{sec:supp-exp} details the experiments: the setup, the user study, the ablations, machine time, the comparisons with hand-drawn inputs, baselines, other feature backbones, and vision--language models, as well as failure cases. \Cref{sec:supp-palettes} uses the pipeline to select thread palettes, and \cref{sec:supp-additional} shows additional qualitative results.

\section{Method details}
\label{sec:supp-method}

All patterns use the settings selected in the user study (\cref{tab:supp-userstudy}) unless stated otherwise. Lengths are given in millimeters on the fabric.

\subsection{Features and salient edges}
\label{sec:supp-features}

\input{figures/step_features}

We resize the image so that its longer side measures 1024 pixels. DINOv3 ViT-B/16 splits it into patches of $16\times16$ pixels, which gives 64 tokens along the longer side. AnyUp upsamples these tokens to a working grid of 1301 cells along the longer side of the pattern, 0.076\,mm per cell at the default size of 99\,mm (\cref{fig:step-features}). At this grid size, the upsampling, the step of the pipeline with the highest memory use, needs up to 24\,GB of GPU memory, the capacity of a single Quadro RTX 6000. With larger grids, and with smaller ones down to about 1024 cells, we observed little qualitative change.

\paragraph{Edge strength.} The thresholds on the edge strength $s$ must not depend on the contrast of the image. The edge strength is the square root of the larger eigenvalue of the structure tensor of the features after smoothing at $\sigma_r$, and we scale it so that its 99th percentile over the object equals 1. All thresholds on $s$ in the following sections refer to this scale.

\subsection{Segmentation}
\label{sec:supp-regions}

\begin{figure}[t]
\centering
\captionsetup[subfigure]{labelformat=empty, justification=centering}
\begin{subfigure}[t]{0.325\columnwidth}\centering
  \includegraphics[width=\linewidth]{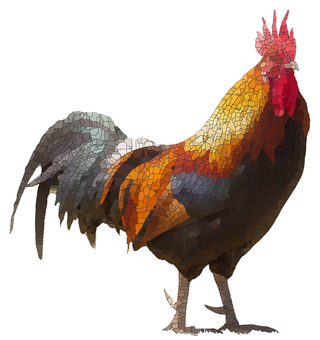}
  \caption{watershed (2482)}
\end{subfigure}\hfill
\begin{subfigure}[t]{0.325\columnwidth}\centering
  \includegraphics[width=\linewidth]{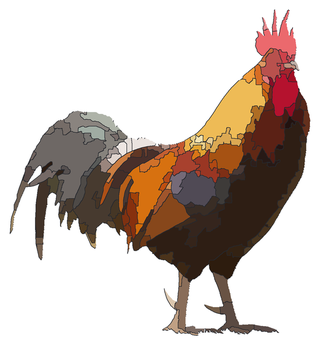}
  \caption{graph merge (161)}
\end{subfigure}\hfill
\begin{subfigure}[t]{0.325\columnwidth}\centering
  \includegraphics[width=\linewidth]{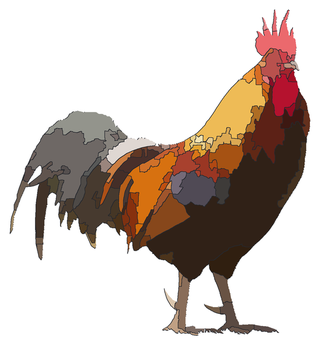}
  \caption{blend merge (123)}
\end{subfigure}
\caption{Segments in their mean color after the watershed, the graph merge, and the blend merge, with the number of segments.}
\label{fig:regions}
\end{figure}

\paragraph{Graph merge.} The watershed of $s$, seeded at every local minimum, yields thousands of atomic segments (\cref{fig:regions}, left). The boundary between two of them is weighted by the mean of $s$ along it times the cosine distance between the mean DINOv3 features of the two segments. Following Felzenszwalb and Huttenlocher~\cite{felzenszwalb2004efficient}, we merge across the lowest-weight boundaries as long as a boundary is weak relative to the internal variation of both sides. We choose the scale constant of this criterion by bisection so that the object ends with $K=162$ segments, none of them too small to fill. Because $K$ is set on the grid, it is the same at every pattern size (\cref{fig:regions}, middle).

\paragraph{Blend merge.} Each segment is sewn with two threads~\cite{zhenyuan2023embroidery}: a top thread of color $\mathbf{c}_{\fg}$ covers a fraction $d(x)$ of a carpet thread of color $\mathbf{c}_{\bg}$, which reproduces the colors $d(x)\,\mathbf{c}_{\fg} + (1-d(x))\,\mathbf{c}_{\bg}$. Adjacent segments whose colors a single thread pair can reproduce add threads and cuts without adding detail. The blend merge therefore greedily joins the adjacent pair whose \emph{union} has the smallest mean residual under a two-thread blend refitted on the union. It stops when this residual reaches $\tau_c = 4$\,\DE, and it never merges across a boundary along which the mean of $s$ exceeds 0.4 (\cref{fig:regions}, right). \Cref{fig:merge} shows two patterns without and with the blend merge.

\begin{figure}[t]
\centering
\setlength{\tabcolsep}{1pt}
\newlength{\mrgw}\setlength{\mrgw}{\dimexpr(\columnwidth-6pt)/4\relax}
\newcommand{\mrglab}[2]{\parbox[t]{\mrgw}{\centering\footnotesize #1\\#2 segments}}
\begin{tabular}{@{}cccc@{}}
  \includegraphics[width=\mrgw]{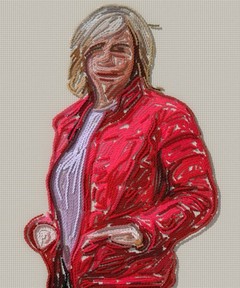} & \includegraphics[width=\mrgw]{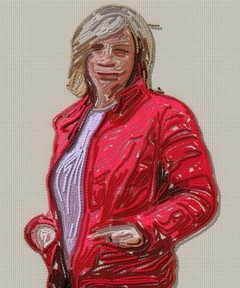} &
  \includegraphics[width=\mrgw]{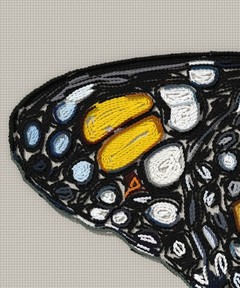} & \includegraphics[width=\mrgw]{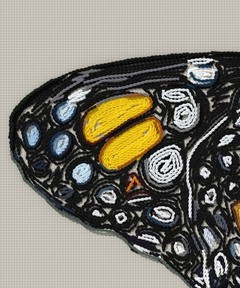} \\[-1pt]
  \mrglab{no merge}{162} & \mrglab{4\,\DE}{63} & \mrglab{no merge}{162} & \mrglab{4\,\DE}{107}
\end{tabular}
\caption{A red jacket and a monarch butterfly without the blend merge and at a tolerance of 4\,\DE.}
\label{fig:merge}
\end{figure}

\subsection{Thread colors}
\label{sec:supp-threads}

The two thread colors and the density $d$ of a segment follow from the first principal component of its pixel colors in CMY space. We place the two ends of this axis at the 10th and 90th percentiles of the projected pixels, because the walls of the color cube would give colors that no pixel of the segment has. A segment whose two ends lie within 8\,\DE receives a single thread. Because interleaved threads look less saturated than the input image, we increase the chroma of both ends by 15\%. All our patterns use these unconstrained colors, except those that we sew (\cref{sec:exp-fabrication}) and those of the palette study (\cref{sec:supp-palettes}). With a palette, each end is replaced by its nearest spool under CIEDE2000~\cite{sharma2005ciede2000}. When both ends of a two-thread segment map to the same spool, the end that loses less moves to its second-nearest spool, so that a gradient wider than the spacing between spools remains a gradient. The thread that covers more of the segment becomes its carpet thread.

\subsection{Direction field}
\label{sec:supp-direction}

\input{figures/step_direction}

The feature tensor provides little directional guidance in two cases. Where the features are flat but the image is not, as on wood grain or at the edge of a highlight, the luminance tensor of \cref{sec:direction} supplies the direction. Where the image itself is flat, as on a bare panel, no local direction is reliable. There, a pixel takes the tensor of the structured area around it through a normalized convolution~\cite{knutsson1993normalized} at a scale of 4\,mm (\cref{fig:step-direction}), whose confidence is a logistic function of the logarithm of the luminance gradient energy. As a result, a bare panel takes a single direction, and the inside of a featureless disc follows its rim, whereas faint but oriented texture, such as the breast feathers of a bird beside its black-and-white head, keeps its own direction.

\paragraph{Border ownership.} At an occluding boundary, the edge of the occluder also orients the rows of the segment behind it, so that they run along a contour that belongs to another object. We therefore estimate relative depth with Depth Anything V2~\cite{yang2024depthv2} and assign a boundary between two segments whose depths differ by more than 4\% of the depth range of the object to the closer segment. The farther segment loses its tensor in a band of about 3\,mm along this boundary, and smoothing runs within depth slabs so that the occluding segment cannot fill the band again (\cref{fig:ownership}).

\subsection{Streamline tracing}
\label{sec:supp-tracing}

\begin{figure}[t]
\centering
\setlength{\tabcolsep}{1pt}
\newlength{\layw}\setlength{\layw}{\dimexpr(\columnwidth-6pt)/4\relax}
\begin{tabular}{@{}cccc@{}}
  \includegraphics[width=\layw]{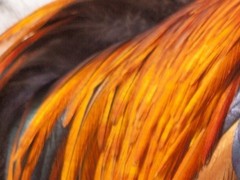} & \includegraphics[width=\layw]{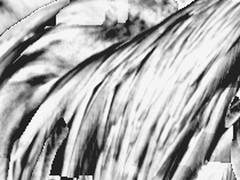} &
  \includegraphics[width=\layw]{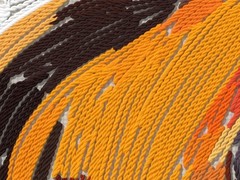} & \includegraphics[width=\layw]{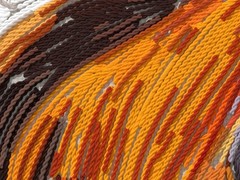} \\[-1pt]
  \footnotesize image & \footnotesize density $d$ & \footnotesize carpet & \footnotesize + top layer
\end{tabular}
\caption{The layers on a 16\,mm window: the input image, the top layer's density $d$ (dark: high), the carpet, and the top layer.}
\label{fig:layers}
\end{figure}

Each layer is filled with evenly spaced streamlines of $\theta$~\cite{jobard1997evenly}, the carpet at a spacing of 0.25\,mm. Top-layer rows of width $w$ at the spacing $w/d(x)$ cover the fraction $d(x)$ of the carpet, which realizes the two-thread blend by construction (\cref{fig:layers}). The covered width $w=0.33$\,mm is larger than the diameter of the thread because a stitch spreads under tension. A row changes color only where the new color holds for at least 2\,mm.

\subsection{Stroke chaining and pruning}
\label{sec:supp-chaining}

\input{figures/chain}

A stroke sewn on its own ends in a thread cut, which takes 12\,s on the embroidery machine that we use (\cref{sec:supp-setup}). Chaining instead connects the strokes of one thread by hops. A hop leaves visible thread on the fabric, so it is valid only if it stays on the object, deviates from the stitch direction $\theta$ by at most 0.4\,mm (its length times the sine of its angle to $\theta$), and either is shorter than about 1.5\,mm or runs within $10^\circ$ of $\theta$ for at most 4\,mm, in which case it reads as a continuation of the row. Chaining starts with a greedy traversal. From the end of the current stroke, the thread hops to the nearest valid entry point on any remaining stroke, and this stroke is split if the entry point lies in its middle. Where no valid hop exists, the thread is cut and the traversal restarts (\cref{fig:chain}, left). Because the traversal never returns to a finished stroke, some strokes still have a valid partner afterward. We join these by a maximum-weight matching of stroke ends~\cite{galil1986efficient} under the same rule, with a union--find structure that rejects cycles.

Where neighboring strokes already cover its area, a short stroke adds stitches and hops without changing the appearance of the pattern. Pruning therefore removes a stroke shorter than $\ell_p = 5$\,mm if nothing visible depends on it. In the top layer, the local tone error, the coverage blurred at $1.5\,w$ against $d$, may grow by at most 0.02. In the carpet, at most 20\% of the footprint of the stroke may become bare fabric. We visit the strokes from the least to the most important and re-score them after each removal, so that only one of two redundant strokes is removed. Matching and pruning (\cref{fig:chain}, middle and right) form the stage that \cref{tab:stages} and the user study list as chaining and pruning, and the greedy traversal is always active.

\subsection{Routing and machine-time budget}
\label{sec:supp-budget}

Thread cuts dominate the machine time. After chaining, the thread is still cut wherever no valid hop leads to an unsewn row: on the rooster, 729 cuts take 146 of its 162\,min. 

We therefore allow the route to run back over rows of the same thread that are already sewn, into the same needle holes, until a valid hop reaches an unsewn row. Ridge threads are routed with the top layer of their color. On the rooster, this routing lowers the machine time from 162 to 74\,min and the thread cuts from 729 to 276.

Even with routing, thread cuts take most of the machine time (\cref{sec:supp-gallery}). Where a shorter machine time matters more than detail, a machine-time budget relaxes three settings together: the longest hop along $\theta$ (4\,mm by default), the blend tolerance $\tau_c$ (4\,\DE), and the number of segments $K$ (162). Longer hops join more strokes into one route, and fewer segments leave fewer separate pieces to sew. We use two budgets, 12\,mm, 12\,\DE, and $K=81$, and 30\,mm, 30\,\DE, and $K=24$. At the second, thread cuts no longer dominate the machine time, so it also raises the minimum stitch length from 0.7 to 1.2\,mm.

\subsection{Ridge threads}
\label{sec:supp-ridges}

A whisker is 0.15 to 0.30\,mm wide, narrower than one thread, and the watershed places it on a segment boundary, where the fill sews it in broken pieces or not at all (\cref{fig:ridge}). A ridge is a maximum of $s$ across the normal of $\theta$ that stands at least $\tau_r = 0.1$ above the median of $s$ over a neighborhood of six thread widths. These ridges and the strips of the object that are too thin to fill are skeletonized, and every branch longer than $\ell_r = 1.5$\,mm becomes one ridge thread, sewn over the fill in the color of the image beneath it. The test is local because a whisker that crosses the fur of the same animal is a weak ridge in absolute terms but a clear one within its neighborhood.

\begin{figure}[t]
\centering
\captionsetup[subfigure]{labelformat=empty, justification=centering}
\begin{subfigure}[t]{0.325\columnwidth}\centering
  \includegraphics[width=\linewidth]{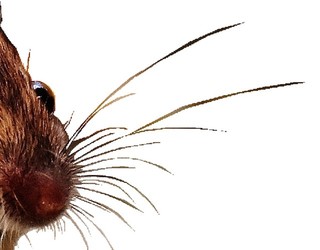}
  \caption{image}
\end{subfigure}\hfill
\begin{subfigure}[t]{0.325\columnwidth}\centering
  \includegraphics[width=\linewidth]{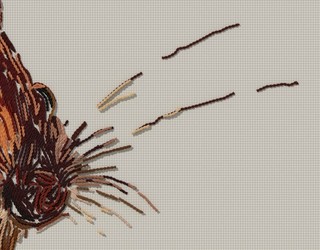}
  \caption{fill only}
\end{subfigure}\hfill
\begin{subfigure}[t]{0.325\columnwidth}\centering
  \includegraphics[width=\linewidth]{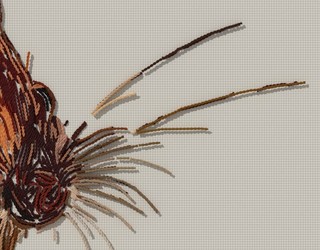}
  \caption{+ ridge threads}
\end{subfigure}
\caption{A mouse's whiskers, sewn without and with ridge threads.}
\label{fig:ridge}
\end{figure}

\section{Experiment details}
\label{sec:supp-exp}

\subsection{Experimental setup}
\label{sec:supp-setup}

We sampled the 100 test images at random before generating any pattern, and each ablation changes a single entry of the configuration. We estimate the machine time from the exported stitch file as the number of stitches at 800 stitches per minute plus 12\,s per thread cut. We measured this duration on the BERNINA B\,770\,QE\,PRO of \cref{sec:exp-fabrication} as the time that a cut adds compared with sewing on without cutting. It includes slowing down, cutting, moving to the next stroke, anchoring the thread, and speeding up again. Thread changes are not included. LPIPS uses the AlexNet variant.

\paragraph{Rendering.} In the renderings, a thread is modeled as two twisted plies, each of which scatters light with the hair model of Chiang~\etal~\cite{chiang2016practical} plus a diffuse lobe. Following Xia~\etal~\cite{xia2025predicting}, we set only the absorption of each spool and the albedo of the lobe, so that a patch of carpet stitches on the fabric reflects the color of the spool under uniform white light. Instead of differentiable rendering, we render this patch once over a range of absorptions and interpolate the resulting table per color channel. A channel lighter than the lightest patch is clamped.

\subsection{User study}
\label{sec:supp-userstudy}

\begin{table}
  \centering
  \caption{Settings of the user study: preference over the initial value with its 95\% interval, and machine time relative to it. Optimizer off except in its own rows. $^*$: selected level.}
  \label{tab:supp-userstudy}
  \footnotesize
  \setlength{\tabcolsep}{3pt}
  \begin{tabular}{@{}llcc@{}}
    \toprule
    setting & level & preference & machine time \\
    \midrule
    \csname @@input\endcsname figures/generated/userstudy_effects_rows.tex
    \bottomrule
  \end{tabular}
\end{table}

\paragraph{Patterns and pairs.} The study varies seven settings (\cref{tab:supp-userstudy}): the input resolution of DINOv3, the blend tolerance $\tau_c$ (off keeps all 162 segments), the direction scale $\sigma_d$, border ownership, the ridge-thread contrast threshold $\tau_r$ (off: no ridge threads), chaining and pruning, and the differentiable stitch optimizer of \cref{sec:supp-ablations}, run for 100 or 400 iterations after tracing. The initial values are the defaults of the pipeline when the study started. For each image, two Morris trajectories~\cite{morris1991factorial} of eight configurations each, chosen so that each of the 972 combinations appears on at least two images, yield 2,319 patterns of 134 UHRSD images. All patterns are in unconstrained colors and path-traced as in our figures. The study shows 15 pairs of patterns per image, 2,010 in total, chosen greedily to balance the levels shown. The two patterns of a pair differ in at least two settings (four in the median), at least one of which is the resolution, the blend tolerance, the direction scale, or border ownership.

\paragraph{Interface and participants.} The web page shows the input image and the two renderings, whose sides are assigned at random, and participants answer A, B, or ``same''. We record no personal data. Between 24 October and 2 November 2026, 1,427 anonymous responses were submitted.

\paragraph{Model.} We model the latent score $u$ of a pattern as a sum of one term per setting level plus, for each setting other than the optimizer, a term for its level combined with the optimizer switched on. For a pair with $\Delta = u_A - u_B$, $P(A) \propto e^{\Delta/2}$, $P(B) \propto e^{-\Delta/2}$, and $P(\text{same}) \propto \nu$~\cite{davidson1970extending}. The image cancels in $\Delta$ because both patterns of a pair show the same image. We fit $u$ and $\nu$ by maximum likelihood ($\nu = 0.60$) and obtain 95\% bootstrap confidence intervals from 2,000 resamples, clustered by session. A likelihood-ratio test favors the interaction terms ($\chi^2(10) = 40.9$, $p < 10^{-4}$). With the optimizer on, for example, a coarse direction scale is penalized less, so \cref{fig:userstudy} and \cref{tab:supp-userstudy} report the effects with the optimizer off.

\paragraph{Validity.} The model reaches an accuracy of 74\% on decisive responses both in leave-one-session-out and in 10-fold image-wise cross-validation, against 76\% training accuracy. There is no position bias: the left pattern won 50.3\% of the decisive responses (interval 46.2 to 54.1\%). The estimates without the largest session correlate at 0.97 with those from all responses, and the split-half reliability over random halves of the sessions is 0.73 (median over splits).

\paragraph{Settings.} With the optimizer off, participants prefer a blend tolerance of 4\,\DE over no merge (probability 0.61, interval 0.51 to 0.71), a direction scale of 0.5\,mm over 2\,mm (0.75, 0.60 to 0.86), and DINOv3 at 1024 pixels over 512 (0.63, 0.54 to 0.72). Patterns without ridge threads are also preferred less, and the study does not resolve a preference between 1024 and 2048 pixels (\cref{tab:supp-userstudy}). Our configuration is preferred over the initial settings with an estimated probability of 0.65, although its interval of 0.45 to 0.80 includes no preference. The responses resolve no effect of border ownership (0.45 without it, 0.34 to 0.59), which increases the angle at which stitches meet an occluding boundary (\cref{fig:ownership}), of a ridge-thread contrast threshold of 0.05 instead of 0.10, or of chaining and pruning. Omitting the blend merge is preferred less even though it lowers LPIPS on 60 of the 100 test images (\cref{tab:stages}). The stitch optimizer is the setting that participants reject most (\cref{fig:userstudy,sec:supp-ablations}).

\paragraph{Metrics.} The agreement of LPIPS with the participants in \cref{sec:exp-userstudy} is measured on pairs whose two patterns both use or both skip the optimizer. When neither pattern used the optimizer, the chosen pattern has the lower LPIPS in only 60\% of the decisive responses in which the two differ (95\% interval 51 to 66\%) and the higher coverage in 44\% (36 to 56\%). Machine time and thread cuts, which account for most of it, are unrelated to the choice (49\% and 46\%), whereas the chosen pattern has more stitches in 62\% of the responses in which the counts differ.

\paragraph{Preference against machine time.} A linear regression of the log machine time over all 2,319 patterns with per-image and per-setting fixed effects ($R^2 = 0.98$) and the preference model together place each configuration in the plane of \cref{fig:front}, which shows the 324 configurations without the stitch optimizer. Our configuration gains an estimated $+0.60$ log-odds over the initial settings for 18\% more machine time and lies near the estimated Pareto front. For a shorter machine time, a blend tolerance of 8\,\DE and a direction scale of 1\,mm save 15\%, and our configuration is preferred over this faster one with an estimated probability of 0.62 (0.47 to 0.75). Turning chaining and pruning off costs 39\% more machine time at the initial settings, for a change in preference that the responses cannot resolve ($+0.10$ log-odds, $-0.41$ to $0.65$).

\paragraph{Limitations.} The 1,427 responses resolve only the large effects, and most intervals in \cref{tab:supp-userstudy} include no effect. The participants are volunteers, not a sample of embroiderers or of buyers, and they judged renderings in unconstrained colors, not stitched fabric.

\subsection{Ablation study}
\label{sec:supp-ablations}

We used the user study results on the 134 parameter-selection images to select the best settings. On the 100 held-out test images, we now measure what each setting and stage does to the pattern. We change one of them at a time in the selected configuration and report the number of segments, the machine time, the thread cuts, the coverage, and LPIPS (\cref{tab:stages,tab:supp-ablations}).

\begin{table}
  \centering
  \caption{Further settings of the direction field and the blend merge, reported as in \cref{tab:inputs}.}
  \label{tab:supp-ablations}
  \footnotesize
  \setlength{\tabcolsep}{2.5pt}
  \begin{tabular}{@{}lrrrrr@{}}
    \toprule
    & segments & time & cuts & coverage & LPIPS \\
    \midrule
    no luminance term                & 0 & +4 & +5 & 0.0 & +5 \\
    no propagation on plain surfaces & 0 & +2 & +2 & $-$0.2 & +7 \\
    direction scale 1\,mm            & 0 & +6 & +9 & +0.4 & 0 \\
    direction scale 2\,mm            & 0 & +16 & +22 & +0.5 & +3 \\
    DINOv3 at 512 pixels             & 0 & +2 & +2 & 0.0 & +2 \\
    blend tolerance 8\,\DE           & $-$27 & $-$9 & $-$13 & +0.1 & +8 \\
    blend tolerance 12\,\DE          & $-$30 & $-$10 & $-$13 & +0.2 & +13 \\
    \bottomrule
  \end{tabular}
\end{table}

\paragraph{Direction field.} A coarser direction scale covers slightly more of the object, by 0.4 points at 1\,mm and 0.5 points at 2\,mm (more on 97 and 99 of the 100 test images). However, it takes 6 and 16\% more machine time, LPIPS rises on 65 images at 2\,mm (\cref{tab:supp-ablations}), and the user study prefers 0.5\,mm over 2\,mm (\cref{sec:supp-userstudy}). Without the propagation of \cref{sec:supp-direction}, the curvature of the direction field on plain surfaces rises on 97 images (\cref{tab:supp-inputs}), and the coverage falls on 87.

\paragraph{Stages.} A blend tolerance of 12\,\DE merges slightly further than 8 and saves only 1\% more machine time (\cref{tab:supp-ablations}). The merge comes at a cost for small features that differ from their surroundings, because they barely raise the mean residual of the union that they join. A tolerance of 4 preserves the eyes of the face on a jacket (\cref{fig:merge}), which are lost at 8\,\DE. Pruning costs 0.1 points of coverage (at most 0.4), because it removes a carpet stroke even when up to a fifth of it becomes bare.

\begin{figure}[t]
\centering
\setlength{\tabcolsep}{1pt}
\begin{tabular}{@{}cc@{}}
  \includegraphics[width=0.49\columnwidth]{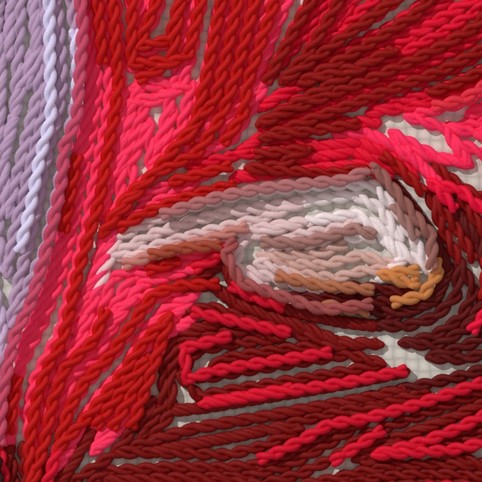} & \includegraphics[width=0.49\columnwidth]{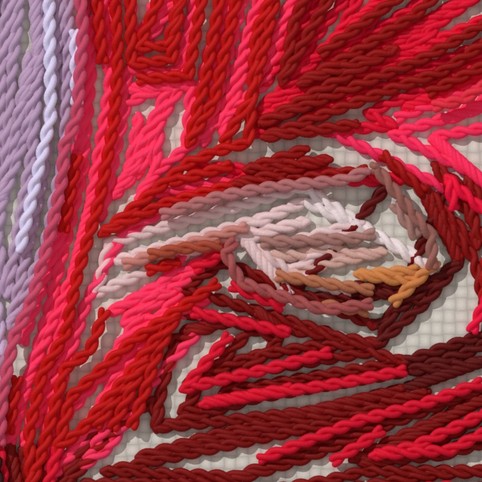} \\[-1pt]
  \footnotesize without & \footnotesize with the stitch optimizer
\end{tabular}
\caption{A 12\,mm window of one pattern without and with the stitch optimizer (400 iterations). The optimized rows are straighter and more parallel but leave more of the fabric bare.}
\label{fig:optimizer}
\end{figure}

\paragraph{Stitch optimizer.} We also tested an inverse optimization after tracing, which moves the top-layer rows so that the pattern, rasterized differentiably with nvdiffrast~\cite{laine2020modular}, matches the input image in mean squared error and SSIM after both are blurred at $2\,w$. Regularizers keep each row smooth and aligned with $\theta$, and the carpet stays fixed. Following Li~\etal~\cite{li2020ipc}, barriers keep the rows inside the object and apart from each other. The tracer of Zhenyuan~\etal~\cite{zhenyuan2023embroidery} seeds rows from sources and sinks and leaves gaps between them, which such an optimizer can close. Ours leaves no gaps, so the optimizer can only push rows together. On the 214 user-study patterns that used it, the median coverage falls from 99.0 to 95.8\%, and resampling the rows into longer stitches removes 32\% of the stitches. The rows become 11\% less curved and more parallel to their neighbors (\cref{fig:optimizer}), yet participants reject the optimizer more than any other setting (\cref{sec:supp-userstudy}).

\subsection{Machine time}
\label{sec:supp-gallery}

Thread cuts account for a median of 72\% of the machine time (interquartile range 67 to 77\%). When the zebra is generated at 50 and at 140\,mm, the largest size for a 15\,cm hoop, the number of segments stays between 154 and 160, because $K$ is set on the grid, whereas the stitches grow with the area ($8.0\times$ for $7.8\times$ the area).

\begin{figure*}[t]
\centering
\newlength{\trh}\setlength{\trh}{\dimexpr(\textwidth-0.40in)*100/590\relax}
\newcommand{\tradepair}[3]{\begin{minipage}[t]{\dimexpr1.950\trh+2pt\relax}\centering
  {\small #2, #3}\\[2pt]
  \begin{tikzpicture}[baseline=(im.south)]
    \node[inner sep=0pt, anchor=south west] (im) at (0,0) {\includegraphics[height=\trh]{tradeoff_#1_full}};
    \begin{scope}[x={(im.south east)}, y={(im.north west)}]
      \draw[white, line width=1.0pt] (0.406,0.335) rectangle (0.667,0.581);
      \draw[black, line width=0.4pt] (0.406,0.335) rectangle (0.667,0.581);
    \end{scope}
  \end{tikzpicture}\hspace{2pt}%
  \includegraphics[height=\trh]{tradeoff_#1_win}
\end{minipage}}
\tradepair{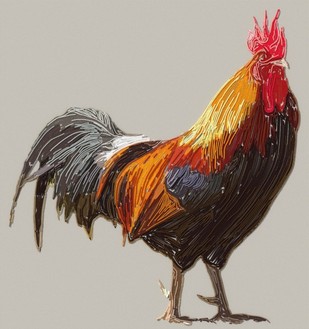}{74\,min}{276 cuts}\hfill
\tradepair{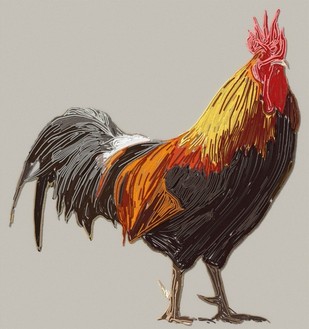}{48\,min}{144 cuts}\hfill
\tradepair{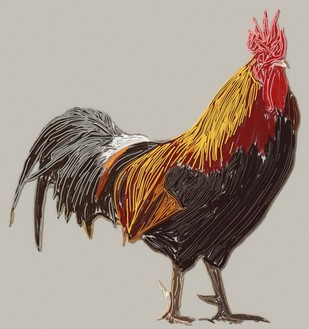}{38\,min}{123 cuts}
\caption{One pattern at three machine-time budgets, each beside a 24\,mm window. Labels: machine time and thread cuts.}
\label{fig:tradeoff}
\end{figure*}

\paragraph{Machine-time budget.}\label{sec:supp-tradeoff} On the rooster, the two budgets of \cref{sec:supp-budget} reach 48\,min (65\% of the default machine time) with 144 thread cuts instead of 276, and 38\,min (51\%) with 123 (\cref{fig:tradeoff}). The number of segments falls from 115 to 35 and 20, and the small color segments are the ones that disappear: the blue-gray patch on the breast and the shades of the neck feathers merge into their neighbors. The coverage stays between 98.4 and 99.3\%, and LPIPS rises from 0.030 to 0.058 and 0.068. Below 55\% of the default machine time, longer hops join no further strokes, and the stitches themselves take half of the time. The longer minimum stitch saves the last 3\,min.

\subsection{Comparison with hand-drawn inputs}
\label{sec:supp-liu}

\begin{figure*}[t]
\centering
\setlength{\tabcolsep}{1pt}\renewcommand{\arraystretch}{0}%
\newlength{\liuh}\setlength{\liuh}{\dimexpr(\textwidth-56pt)*1000/4404\relax}
\newlength{\liusw}\newlength{\liush}\newlength{\liugh}
\newcommand{\liurow}[1]{%
  \includegraphics[height=\liuh]{liu_cherry_#1} & \includegraphics[height=\liuh]{liu_feather_#1} &
  \includegraphics[height=\liuh]{liu_sunset_#1} & \includegraphics[height=\liuh]{liu_aurora_#1} &
  \includegraphics[height=\liuh]{liu_mountain_#1}}
\newcommand{\liusmall}[2]{\sbox0{\includegraphics[height=\liuh]{liu_#1_liu}}\setlength{\liusw}{\dimexpr(\wd0-1pt)/2-0.6pt\relax}%
  {\setlength{\fboxsep}{0pt}\setlength{\fboxrule}{0.3pt}%
  \fcolorbox{black!25}{white}{\includegraphics[width=\liusw]{liusmall_#1_#2_seg}}\hspace{1pt}%
  \fcolorbox{black!25}{white}{\includegraphics[width=\liusw]{liusmall_#1_#2_dir}}}}
\newcommand{\liusmallrow}[1]{\liusmall{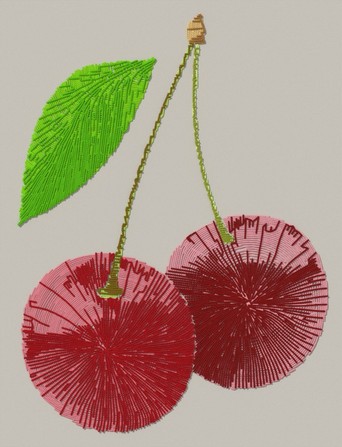}{#1} & \liusmall{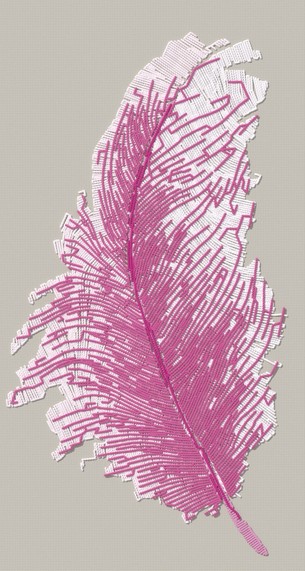}{#1} & \liusmall{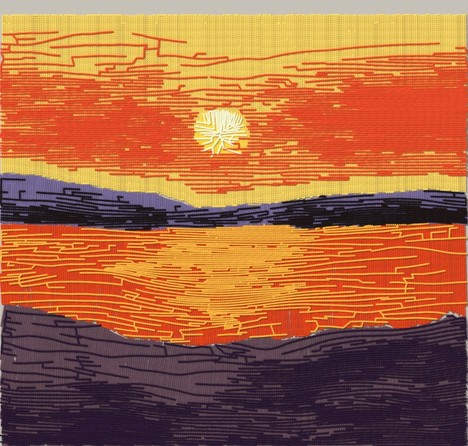}{#1} &
  \liusmall{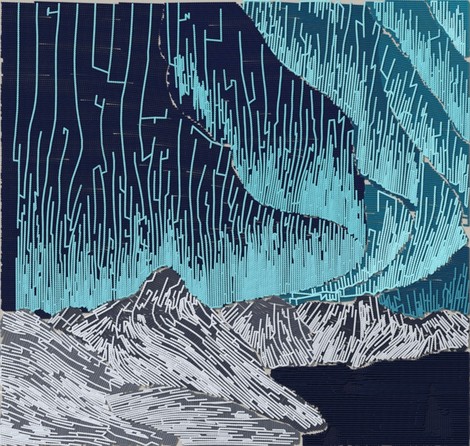}{#1} & \liusmall{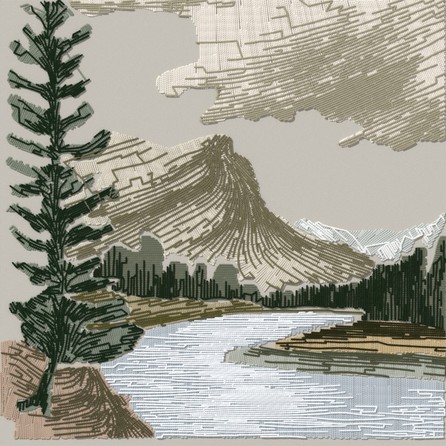}{#1}}
\newcommand{\liumax}[1]{\settoheight{\dimen0}{\liusmall{#1}{theirs}}\ifdim\dimen0>\liush\setlength{\liush}{\dimen0}\fi}
\liumax{cherry}\liumax{feather}\liumax{sunset}\liumax{aurora}\liumax{mountain}%
\setlength{\liugh}{\dimexpr\liuh+4pt+\liush\relax}%
\newcommand{\liuside}[2][\liuh]{\rotatebox{90}{\parbox{#1}{\centering\footnotesize #2}}}
\newcommand{\liugroup}[1]{\smash{\begin{tikzpicture}[baseline=0pt]
    \draw[black!60, line width=0.4pt] (2pt,0) -- (0,0) -- (0,\liugh) -- (2pt,\liugh);
    \node[rotate=90, anchor=south, inner sep=0pt, font=\footnotesize] at (-2.5pt,0.5\liugh) {\strut #1};
  \end{tikzpicture}}}
\begin{tabular}{@{}r@{\hspace{2pt}}c@{\hspace{3pt}}ccccc@{}}
  & \liuside{input image} & \liurow{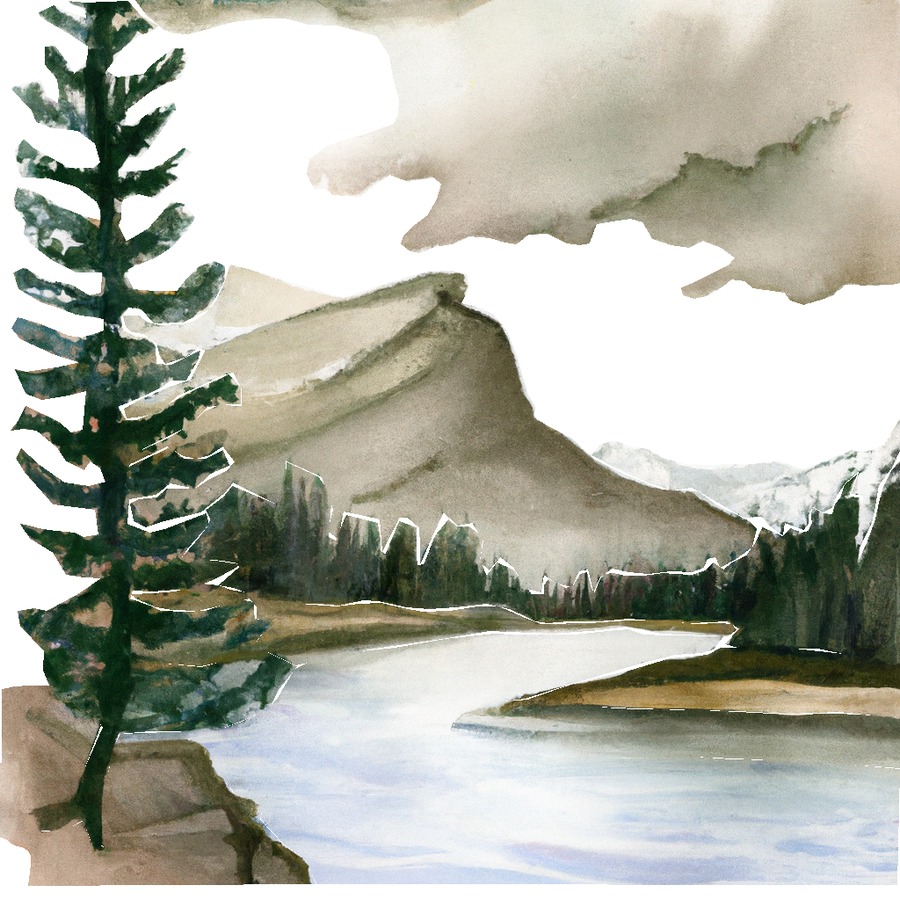} \\[4pt]
  & \liuside[\liush]{additional input} & \liusmallrow{theirs} \\[4pt]
  \liugroup{Zhenyuan~\etal} & \liuside{pattern} & \liurow{liu} \\[4pt]
  & \liuside[\liush]{generated segments and direction} & \liusmallrow{ours} \\[4pt]
  \liugroup{ours} & \liuside{pattern} & \liurow{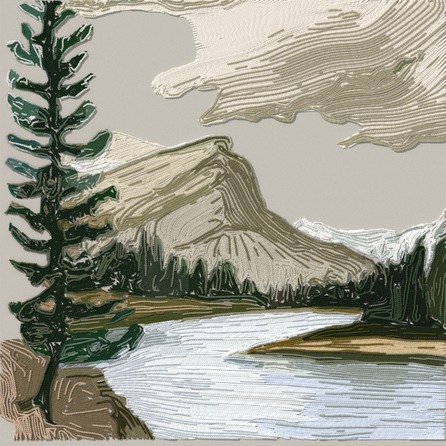} \\[4pt]
  & \liuside{ours, $K$ = theirs} & \liurow{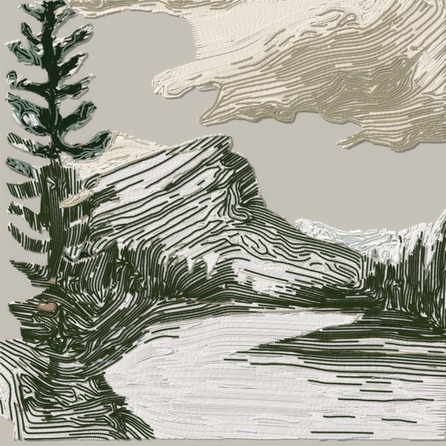}
\end{tabular}
\caption{Qualitative comparison with Zhenyuan~\etal~\cite{zhenyuan2023embroidery} on the five examples with available inputs, in unconstrained colors. Their method needs additional input drawn by hand: regions and direction strokes (orange), from which a direction field is interpolated (the cherry's strokes were not kept). Our method generates the segments and the direction field from the image. Bottom row: ours with $K$ set to their number of regions.}
\label{fig:liu-all}
\end{figure*}

\begin{table}
  \centering
  \caption{Patterns of Zhenyuan~\etal (hand-drawn inputs), ours, and ours with $K$ set to their number of regions, in unconstrained colors with a 0.4\,mm thread at the original size. LPIPS is measured against the input image.}
  \label{tab:liu}
  \footnotesize
  \setlength{\tabcolsep}{2.5pt}
  \begin{tabular}{@{}llrrrrrr@{}}
    \toprule
    & & segments & colors & cuts & \begin{tabular}[b]{@{}c@{}}time\\(min)\end{tabular} & \begin{tabular}[b]{@{}c@{}}coverage\\(\%)\end{tabular} & LPIPS \\
    \midrule
    cherry   & theirs & 6 & 12 & 0 & 23 & 96.1 & 0.082 \\
             & ours & 25 & 109 & 144 & 48 & 99.3 & 0.045 \\
             & ours, $K = 6$ & 6 & 77 & 111 & 41 & 99.6 & 0.053 \\
    \midrule
    feather  & theirs & 3 & 6 & 0 & 16 & 96.2 & 0.115 \\
             & ours & 155 & 430 & 324 & 82 & 98.8 & 0.061 \\
             & ours, $K = 3$ & 3 & 182 & 60 & 31 & 99.5 & 0.120 \\
    \midrule
    sunset   & theirs & 5 & 10 & 0 & 51 & 99.5 & 0.261 \\
             & ours & 137 & 644 & 440 & 136 & 99.0 & 0.082 \\
             & ours, $K = 5$ & 5 & 397 & 212 & 89 & 99.2 & 0.289 \\
    \midrule
    aurora   & theirs & 16 & 32 & 0 & 50 & 98.8 & 0.240 \\
             & ours & 90 & 660 & 430 & 136 & 98.7 & 0.083 \\
             & ours, $K = 16$ & 15 & 531 & 265 & 104 & 99.1 & 0.156 \\
    \midrule
    mountain & theirs & 10 & 20 & 0 & 40 & 96.2 & 0.123 \\
             & ours & 116 & 556 & 540 & 149 & 98.4 & 0.062 \\
             & ours, $K = 10$ & 10 & 305 & 445 & 131 & 99.0 & 0.174 \\
    \bottomrule
  \end{tabular}
\end{table}

\paragraph{Protocol.} We regenerate the patterns of Zhenyuan~\etal with their released code from the regions and direction strokes that they drew, at the settings of their paper: a 0.4\,mm thread on a pattern 99\,mm across. For five of their examples, the drawn regions and direction fields are available. Our pipeline runs on the same images with the union of their regions as the object mask, at the same size, and with the same 0.4\,mm thread instead of our 0.33\,mm, so that both patterns cover the same area with threads of the same width. Both use unconstrained colors, where each of their regions takes the two thread colors that their method computes before it would select spools.

\paragraph{Results.} Each of their regions is sewn with one pair of threads along a direction field that a few strokes define, so each cherry, for example, radiates from one point. The small panels of \cref{fig:liu-all} compare these hand-drawn regions and fields with the segments and fields that our method generates from the image. Our stitch counts are within 17\% of theirs, so the difference in machine time stems from thread cuts.

\paragraph{Matched number of segments.} For the bottom row of \cref{fig:liu-all}, $K$ is set to their number of regions, and the blend merge, run as usual, merges one pair of segments on the aurora and none on the other examples. LPIPS then rises by 18 to 254\% relative to our default. Relative to theirs, it is 35\% lower on the cherry and the aurora and 5\% higher on the feather. On the sunset and the mountain, LPIPS is 11 and 42\% higher than theirs, because so few segments merge color bands that the user separated by hand. The machine time falls by 12 to 62\% and remains 1.7 to 3.3 times theirs.

\subsection{Baselines}
\label{sec:supp-colors}

\begin{figure}[t]
\centering
\captionsetup[subfigure]{labelformat=empty, justification=centering}
\begin{subfigure}[t]{0.325\columnwidth}\centering
  \includegraphics[width=\linewidth]{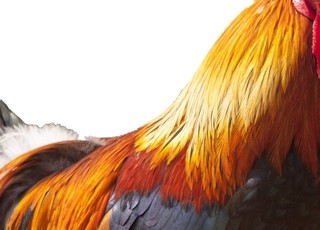}
  \caption{image}
\end{subfigure}\hfill
\begin{subfigure}[t]{0.325\columnwidth}\centering
  \includegraphics[width=\linewidth]{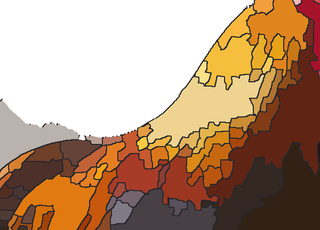}
  \caption{from colors}
\end{subfigure}\hfill
\begin{subfigure}[t]{0.325\columnwidth}\centering
  \includegraphics[width=\linewidth]{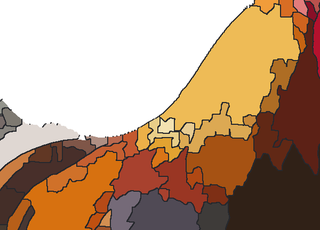}
  \caption{from DINOv3}
\end{subfigure}
\caption{Segments from the structure tensor of the pixel colors and of DINOv3 features, each in its mean color.}
\label{fig:tensor}
\end{figure}

\begin{figure}[t]
\centering\footnotesize
\setlength{\tabcolsep}{1pt}
\newcommand{\inrow}[1]{\rotatebox{90}{\makebox[0.315\columnwidth]{#1}}}
\begin{tabular}{@{}cccc@{}}
  \inrow{edge tangent flow} & \includegraphics[width=0.315\columnwidth]{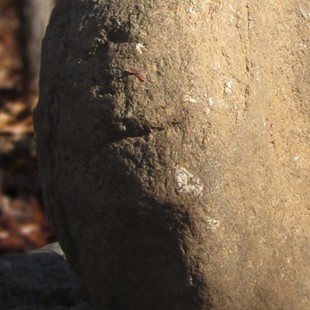} & \includegraphics[width=0.315\columnwidth]{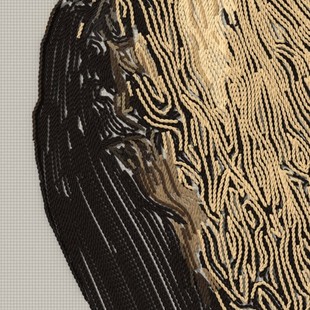} & \includegraphics[width=0.315\columnwidth]{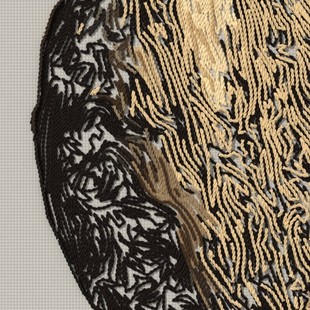} \\
  \inrow{SAM~3 masks} & \includegraphics[width=0.315\columnwidth]{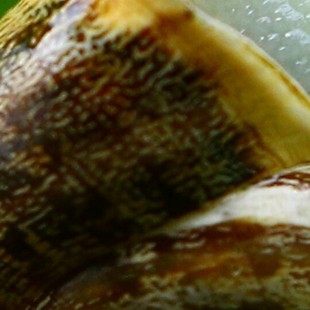} & \includegraphics[width=0.315\columnwidth]{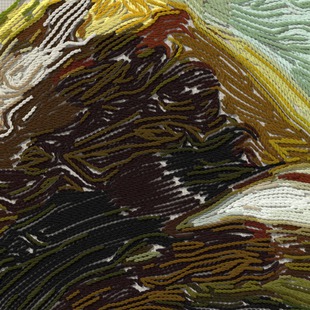} & \includegraphics[width=0.315\columnwidth]{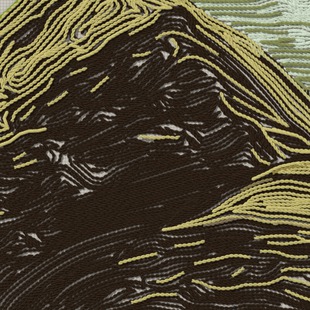} \\
  \inrow{one angle} & \includegraphics[width=0.315\columnwidth]{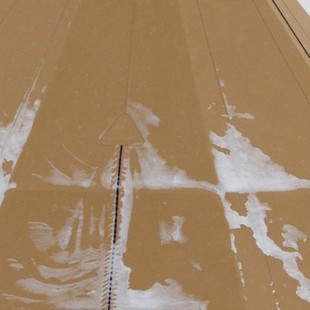} & \includegraphics[width=0.315\columnwidth]{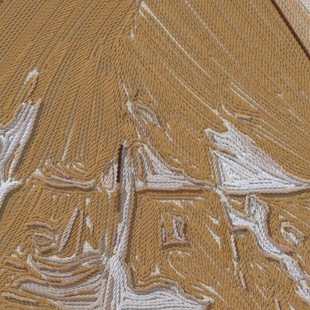} & \includegraphics[width=0.315\columnwidth]{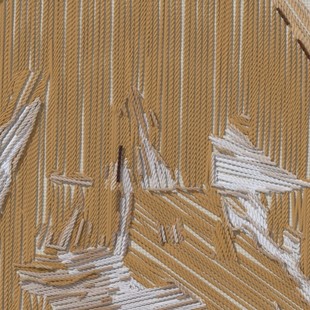} \\[1pt]
  & image & ours & alternative
\end{tabular}
\caption{A 30\,mm window of three test patterns, each with one input replaced: the direction field by edge tangent flow, the segmentation by SAM~3 masks, and the direction field by one angle per segment.}
\label{fig:inputs}
\end{figure}

\begin{table}
  \centering
  \caption{Baselines and two ablations of the direction field on the 100 test images: median per-image change of \DE relative to ours (4.1), number $n$ of images on which it rises, median curvature of the direction field on plain surfaces, and median angle to our direction.}
  \label{tab:supp-inputs}
  \footnotesize
  \setlength{\tabcolsep}{3pt}
  \begin{tabular}{@{}lrrrr@{}}
    \toprule
    & \DE & $n$ & \begin{tabular}[b]{@{}c@{}}curvature\\($^\circ$/mm)\end{tabular} & \begin{tabular}[b]{@{}c@{}}angle to\\ours ($^\circ$)\end{tabular} \\
    \midrule
    ours                    & --         & --  & 3.6  & --   \\
    CIELAB colors           & +2\%       & 62  & 4.3  & 2.2  \\
    SLIC superpixels        & +9\%       & 88  & 4.4  & 0.4  \\
    edge tangent flow       & +8\%       & 90  & 34.9 & 8.7  \\
    SAM~3 masks             & +27\%      & 95  & 4.0  & 0.4  \\
    one angle per segment   & +14\%      & 97  & 0    & 15.6 \\
    no luminance term       & +1\%       & 67  & 3.6  & 2.9  \\
    no propagation          & +1\%       & 57  & 18.3 & 0.1  \\
    \bottomrule
  \end{tabular}
\end{table}

Each baseline replaces one input and keeps all other stages, including stitch generation (\cref{tab:supp-inputs}). \Cref{fig:inputs} shows three of them. We implement the baselines as follows:
\begin{itemize}
  \item \textbf{CIELAB colors:} The pixel colors in CIELAB, divided by 100, replace the features everywhere: in the edge strength $s$, in the graph merge, and in the direction field.
  \item \textbf{SLIC superpixels}~\cite{achanta2012slic}\textbf{:} We merge 162 superpixels in CIELAB (compactness 10) with our blend merge, using the edge strength of the colors as the ridge test. The direction field is ours.
  \item \textbf{Edge tangent flow}~\cite{kang2007coherent}\textbf{:} The tangents of the lightness gradients, smoothed in three iterations with a disk of radius 1\,mm and the magnitude and direction weights of the method, define the direction field. The segmentation is ours.
  \item \textbf{SAM~3 masks}~\cite{carion2025sam3}\textbf{:} We run SAM~3 in the manner of the automatic mask generator of SAM at its finest granularity, with a $64\times64$ grid of point prompts on the bounding box of the object and on four overlapping crops of two thirds its size, and with the thresholds on predicted IoU and stability lowered to 0.7 and 0.85. We paint the masks from the largest to the smallest, so that smaller masks stay on top, and pieces too small to fill join their nearest segment. The direction field is ours.
  \item \textbf{One angle per segment:} Each segment takes the direction of least change of its summed CIELAB structure tensor, as a commercial auto-digitizer fills a region~\cite{goldman2004patent}.
\end{itemize}

Color edges inside one part split it. On the hackles of the rooster, the colors yield 141 segments and the features 123 (\cref{fig:tensor}). SLIC superpixels, merged by the same rule, end with a median of 89 segments instead of 121. One angle per segment requires 45\% of the stitches in the median, and fewer on all 100 images, because its rows are straight and its stitches long.

\subsection{Feature backbones}
\label{sec:supp-backbones}

\begin{figure*}[t]
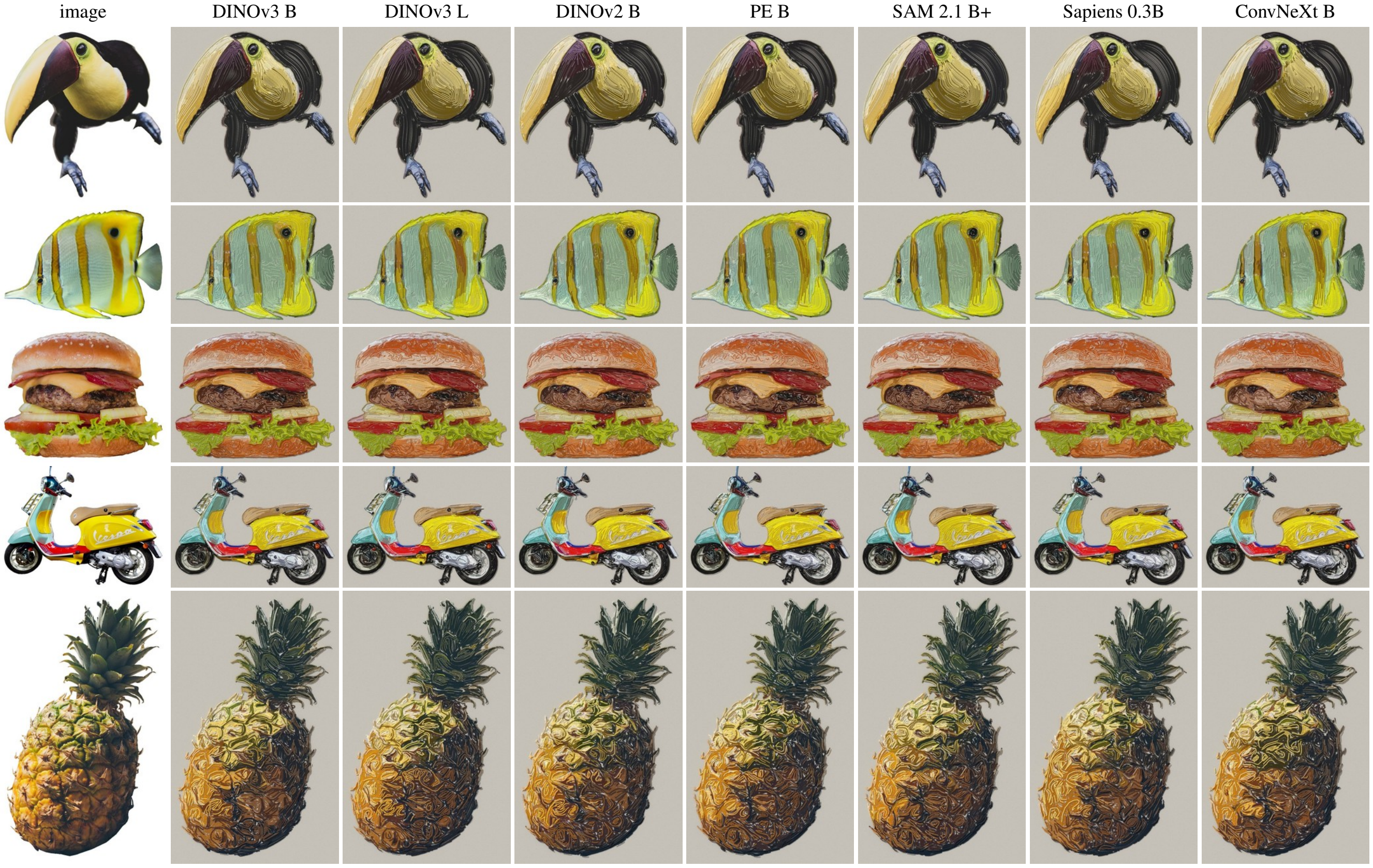

  \centering
  \scriptsize
  \setlength{\tabcolsep}{0.8pt}
  \renewcommand{\arraystretch}{0.6}
  \newcommand{\bb}[2]{\includegraphics[width=0.1225\linewidth]{backbones/#1_#2}}
  \newcommand{\bbrow}[1]{\bb{#1}{photo} & \bb{#1}{dinov3_b} & \bb{#1}{dinov3_l} & \bb{#1}{dinov2_b} & \bb{#1}{pe_spatial_b} & \bb{#1}{sam2_bplus} & \bb{#1}{sapiens_03b} & \bb{#1}{convnext_b}}
  \begin{tabular}{@{}cccccccc@{}}
    image & DINOv3 B & DINOv3 L & DINOv2 B & PE B & SAM~2.1 B+ & Sapiens 0.3B & ConvNeXt B \\[2pt]
    \bbrow{uhrsd_0715} \\
    \bbrow{uhrsd_0005} \\
    \bbrow{uhrsd_0505} \\
    \bbrow{uhrsd_0938} \\
    \bbrow{uhrsd_0766} \\
  \end{tabular}
  \caption{Patterns from seven feature backbones, one per column. DINOv3 B is our default.}
  \label{fig:supp-backbones}
\end{figure*}

AnyUp upsamples the tokens of any encoder, so DINOv3 ViT-B/16 can be exchanged without any other change. We tested six other backbones: DINOv3 ViT-L/16, DINOv2 ViT-B/14 with registers~\cite{oquab2024dinov2,darcet2024registers}, the spatial Perception Encoder ViT-B/16~\cite{bolya2025perception}, the image encoder of SAM~2.1 (Hiera-B+)~\cite{ravi2025sam2}, Sapiens~0.3B (a ViT-L/16 pretrained on images of people)~\cite{khirodkar2024sapiens}, and the stride-16 stage of ConvNeXt-B~\cite{liu2022convnet}. Each backbone receives the image at 1024 pixels on its longer side (SAM~2.1 at its fixed $1024\times1024$ input), and AnyUp upsamples its tokens to the working grid. We ran all seven backbones on 12 UHRSD objects in the configuration of \cref{sec:exp-setup}.

The segments split at different places (SAM~2.1 produces 6\% more of them in the median pattern), but the patterns look alike (\cref{fig:supp-backbones}). Over the 12 objects, the median change relative to DINOv3 is at most 4.5\% in LPIPS (from $-4.5\%$ for SAM~2.1 to $+4.2\%$ for Sapiens), 0.1 points in coverage, and 3.6\% in machine time. For comparison, DINOv3 itself changes LPIPS by 1.9\% when it receives the image at 1008 instead of 1024 pixels, and its segment boundaries move about as much as with another encoder: the mean boundary F-measure against the default at a tolerance of 0.5\,mm is 0.81 to 0.87 for the six encoders and 0.89 for the resized input. The pipeline is therefore not tied to DINOv3.

\subsection{Vision--language models}
\label{sec:supp-vlm}

\paragraph{Protocol.} We gave five models the input image, a copy with a millimeter grid, and a one-page specification of the machine, which states the frame, the 0.33\,mm thread in any color, the stitch rules, the cost model, and a budget of 3000 vertices. We asked for stitch polylines in a single zero-shot, text-only attempt on each of 12 images from ECSSD~\cite{shi2016ecssd}, Oxford Flowers~\cite{nilsback2008automated}, and COCO~\cite{lin2014microsoft}, the images on which we developed chaining and pruning. The models are Claude Opus~5.5 and Fable~5.1, run through the Claude Code command-line tool with every tool disabled, and the open-weight Qwen3.8~27B, Gemma~4~12B, and Gemma~3~12B. We tested no GPT or Gemini model. In a sixth variant, Fable~5.1 acted as a coding agent: it wrote a program on three other images, which we ran unchanged on the 12 images. \Cref{fig:vlm-flower} shows this program under the name Fable~5.1. It omits Fable~5.1 prompted directly, which ran out of output tokens on that image, the only one of the 12 that it did not answer. The same export code applies the stitch rules of the machine to every file, and the same evaluation code scores every pattern.

\paragraph{Results.} The 12B models sew almost nothing (median coverage 2\% and 7\%), and Qwen3.8 fills flat silhouettes (65\%, at worst 24\%). The strongest models, Opus~5.5 and Fable~5.1, place the parts and the pose of an object, but then sew each part as one segment of parallel rows and draw a texture that is not in the image (\cref{fig:vlm-flower}). They cover a median of 86\% and 82\% of the object, use a median of 12 and 14 thread colors against 321 for ours, and shade with a few flat bands at most. The program covers a median of 96\% in a median of 10.6\,min, against 92\,min for ours, and places 2\% of its thread off the object. It fails where its background removal keeps the wrong pixels: it covers 9\% of a white snowboard on snow and less than half of two other objects. With the object mask and no vertex budget, our patterns take 7 to 14 times the machine time of Opus~5.5, Fable~5.1, and the program (ratios of the medians).

\subsection{Failure cases}
\label{sec:supp-failures}

\begin{figure}[t]
\centering
\setlength{\tabcolsep}{1pt}
\begin{tabular}{@{}ccc@{}}
  \includegraphics[width=0.322\columnwidth]{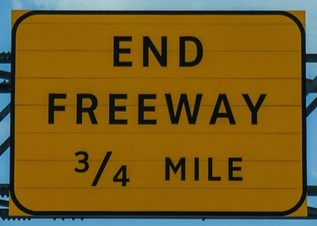} & \includegraphics[width=0.322\columnwidth]{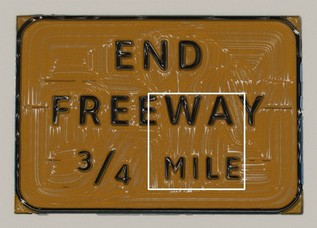} & \includegraphics[width=0.322\columnwidth]{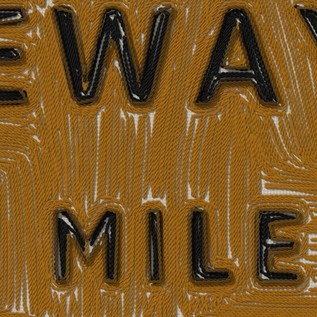} \\[-1pt]
  \footnotesize image & \footnotesize ours & \footnotesize window \\[2pt]
  \includegraphics[height=0.5\columnwidth]{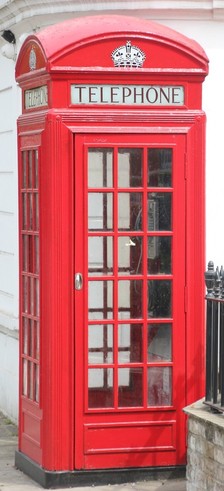} & \includegraphics[height=0.5\columnwidth]{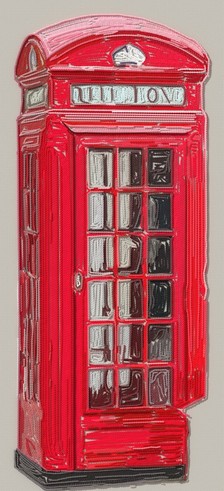} & \includegraphics[height=0.5\columnwidth]{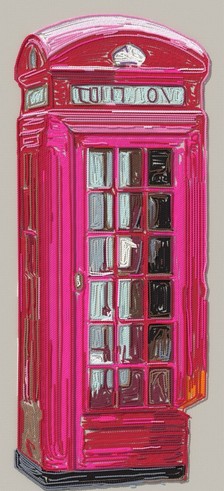} \\[-1pt]
  \footnotesize image & \footnotesize free colors & \footnotesize 28 spools
\end{tabular}
\caption{Failure cases: a flat road sign with a 30\,mm window (top) and a telephone box in unconstrained colors and on 28 spools (bottom).}
\label{fig:failures}
\end{figure}

\begin{figure}[t]
\centering
\setlength{\tabcolsep}{1pt}
\begin{tabular}{@{}ccc@{}}
  \includegraphics[width=0.322\columnwidth]{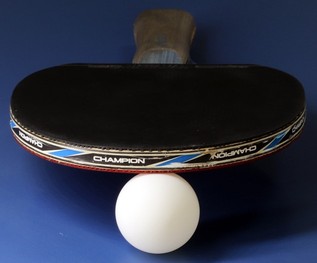} & \includegraphics[width=0.322\columnwidth]{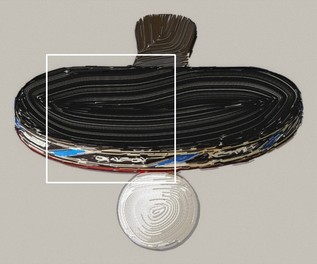} & \includegraphics[width=0.322\columnwidth]{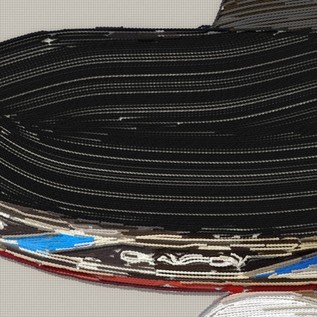} \\[-1pt]
  \footnotesize image & \footnotesize ours & \footnotesize window
\end{tabular}
\caption{The flat black face of a table-tennis bat, with a 40\,mm window. Columns as in \cref{fig:failures}.}
\label{fig:failures-more}
\end{figure}

\Cref{fig:failures} shows two open problems. First, around the letters of a flat road sign, the stitch rows break apart. The flat black face of a table-tennis bat shows the same weakness on plain surfaces: the rows keep one direction but leave gaps between them (\cref{fig:failures-more}). Second, on a palette of 28 spools, mapping each color to its closest spool turns the red of a telephone box magenta.

\section{Palette selection}
\label{sec:supp-palettes}

\begin{figure}[t]
\centering
\includegraphics[width=\linewidth]{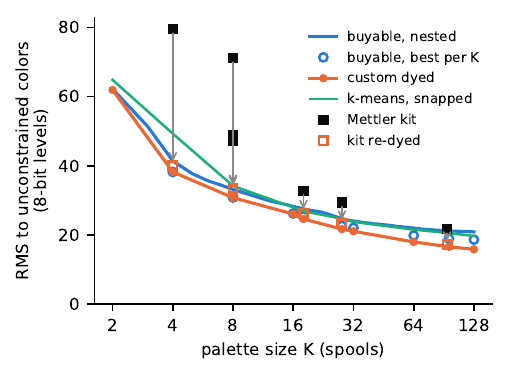}\\[2pt]
\includegraphics[width=\linewidth]{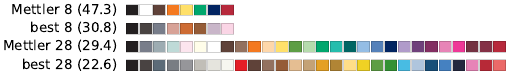}
\caption{Top: held-out error by palette size, with Mettler's kits (squares) and the same kits re-dyed (arrows). Bottom: two kits and the best palettes of their size.}
\label{fig:palettes}
\end{figure}

Our patterns use unconstrained thread colors, whereas a machine sews from the spools at hand, and the kits that thread manufacturers sell need not suit in-the-wild images. Because our pipeline is fully automatic, we can score a palette on an entire dataset of images and optimize it. We score a palette by how much mapping every thread color to its nearest spool (\cref{sec:supp-threads}) changes a pattern, measured as the RMS difference of the two flat rasterizations in 8-bit levels. With the stitches fixed, this difference is a quadratic form in the color changes of the threads, so any palette is scored without rendering. We score against the unconstrained pattern and not against the input image, because the latter would reward palettes that undo the color errors of the pattern itself.

\paragraph{Search.} On the UHRSD test images, with 5-fold cross-validation over images, a buyable palette grows greedily from the best pair of the 351 Mettler Poly Sheen colors and is then refined by swapping spools. A custom palette optimizes the colors themselves within the convex hull of the catalog, which stands in for the gamut that a dyer can reach. Both searches are local, so the custom palettes are a lower bound on the gain of dyeing.

\paragraph{Results.} On held-out images, the kits that Mettler sells are far from the best palette of their size (\cref{fig:palettes}): their error is 47.3 against 30.8 at 8 spools and 29.4 against 22.6 at 28. Only the 96-spool kit comes close (21.7 against 19.0). Colors dyed anywhere inside the gamut of the catalog gain less than 1\% up to 16 spools and 4 to 15\% from 28 to 128, so a small palette is limited by its size, not by the catalog. We will release the best palette of every size with the code.

\paragraph{Complete patterns.} On 132 curated UHRSD images, we ran the complete pipeline with the Mettler 8- and 28-spool kits and with the best 8 and 28 spools (\cref{tab:supp-palettes-real}). The best 28 spools are closer to the unconstrained pattern than the kit on 124 of the 132 images, and the best 8 spools are closer than the 8-spool kit on 126. The best 28 spools are also closer to the input image in LPIPS on 84\% of the images. The proxy score preserves the order of the palettes but underestimates the measured RMS by 13 to 30\%.

\begin{table}[t]
\centering\small
\caption{Means over 132 curated UHRSD images, against the unconstrained pattern (RMS, LPIPS) and the input image (LPIPS, blurred / sharp). Last column: thread colors per pattern.}
\label{tab:supp-palettes-real}
\setlength{\tabcolsep}{3pt}
\begin{tabular}{@{}lrrcr@{}}
\toprule
palette & RMS & LPIPS & LPIPS image & colors \\
\midrule
unconstrained & --   & --    & 0.054 / 0.257 & 313 \\
Mettler 8     & 55.8 & 0.207 & 0.207 / 0.335 & 6.8 \\
best 8        & 42.1 & 0.166 & 0.177 / 0.315 & 7.2 \\
Mettler 28    & 40.7 & 0.146 & 0.139 / 0.297 & 13.9 \\
best 28       & 34.8 & 0.122 & 0.115 / 0.283 & 16.2 \\
\bottomrule
\end{tabular}
\end{table}

\section{Additional results}
\label{sec:supp-additional}

\subsection{Pipeline intermediates}
\label{sec:supp-intermediates}

\Cref{fig:supp-gallery-c,fig:supp-gallery-d} show every intermediate result of the pipeline of \cref{fig:overview} for sixteen UHRSD test images drawn at random. We traversed the UHRSD test images in a seeded random order and kept each image unless it showed a person, showed a thin wiry object, or was too dark or too small to read at this size, with at most four images per kind of subject (3 animals, a dish, 4 objects, 3 vehicles, 2 buildings, 2 landscapes, and a window box of flowers). The patterns use our configuration (\cref{sec:exp-setup}) and unconstrained thread colors.

\begin{figure*}[p]
\centering
\input{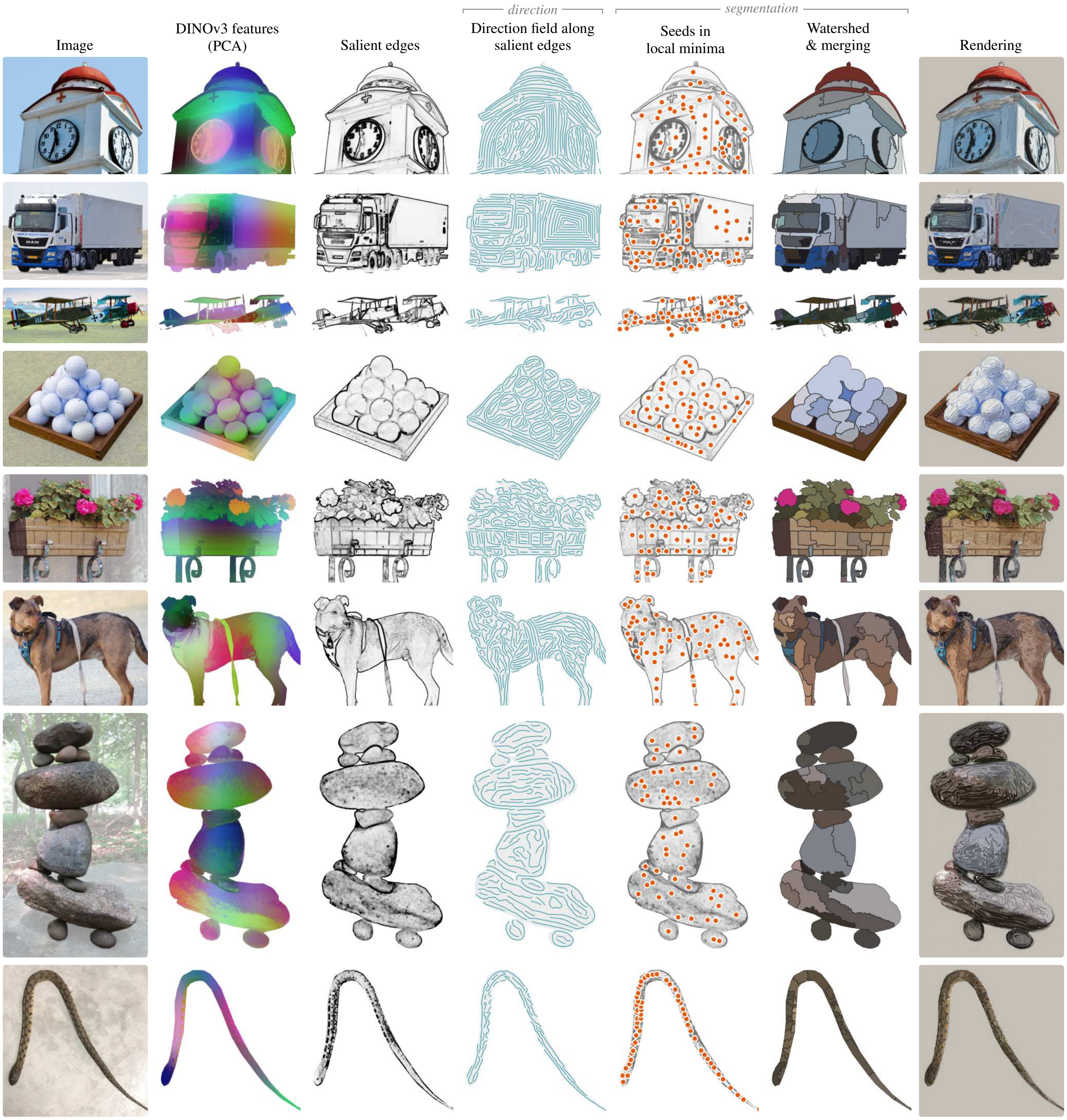}
\caption{Pipeline intermediates for sixteen random UHRSD test images (continued in \cref{fig:supp-gallery-d}): image, features, edge strength $s$, direction field, seeds, segments, and path-traced pattern. The seed and segment columns use 60 seeds.}
\label{fig:supp-gallery-c}
\end{figure*}

\begin{figure*}[p]
\centering
\input{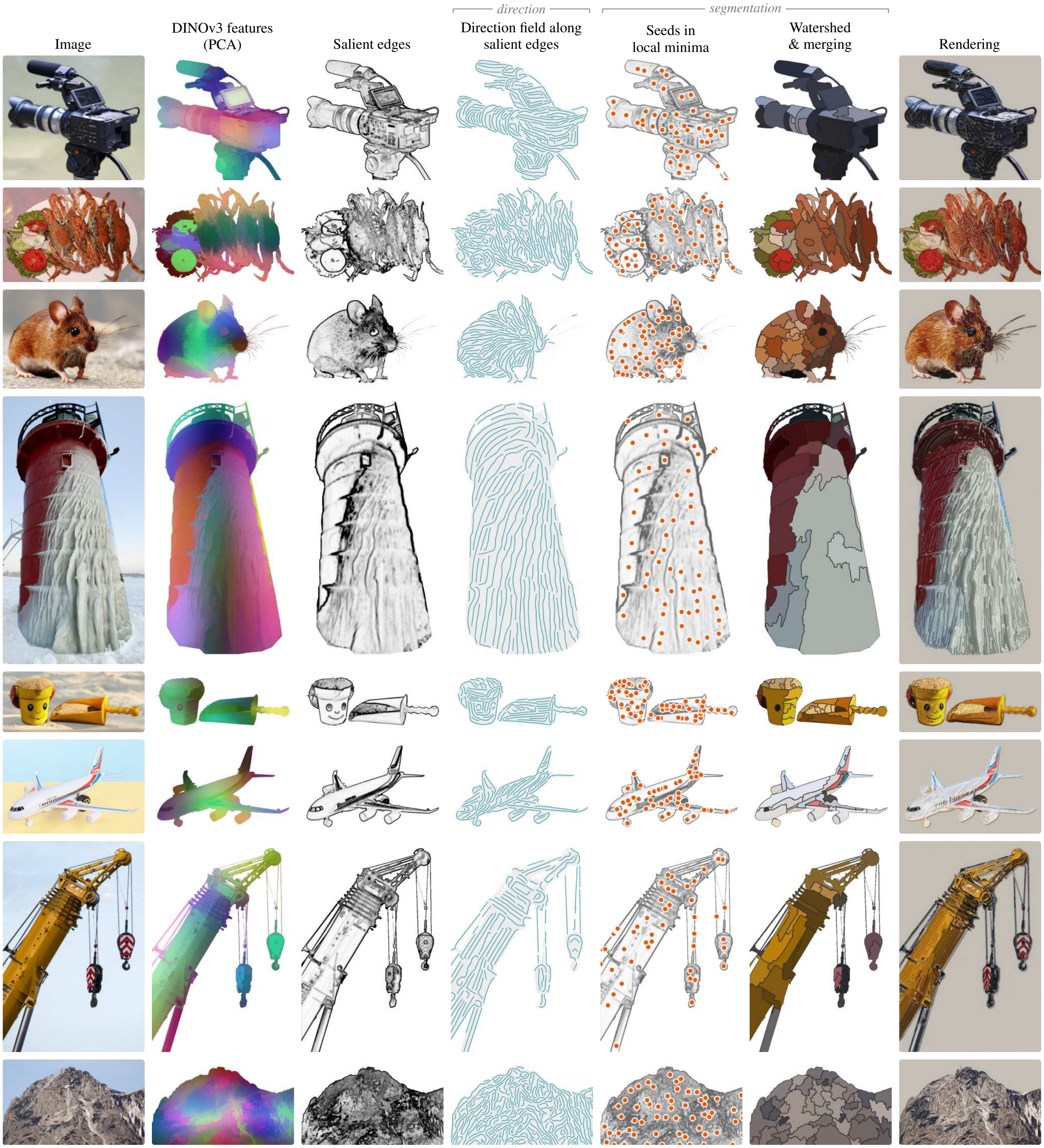}
\caption{Pipeline intermediates for random images, continued from \cref{fig:supp-gallery-c}. Columns as there.}
\label{fig:supp-gallery-d}
\end{figure*}

\subsection{More patterns}
\label{sec:supp-more}

\begin{figure*}[p]
\centering
\includegraphics[width=6.835in]{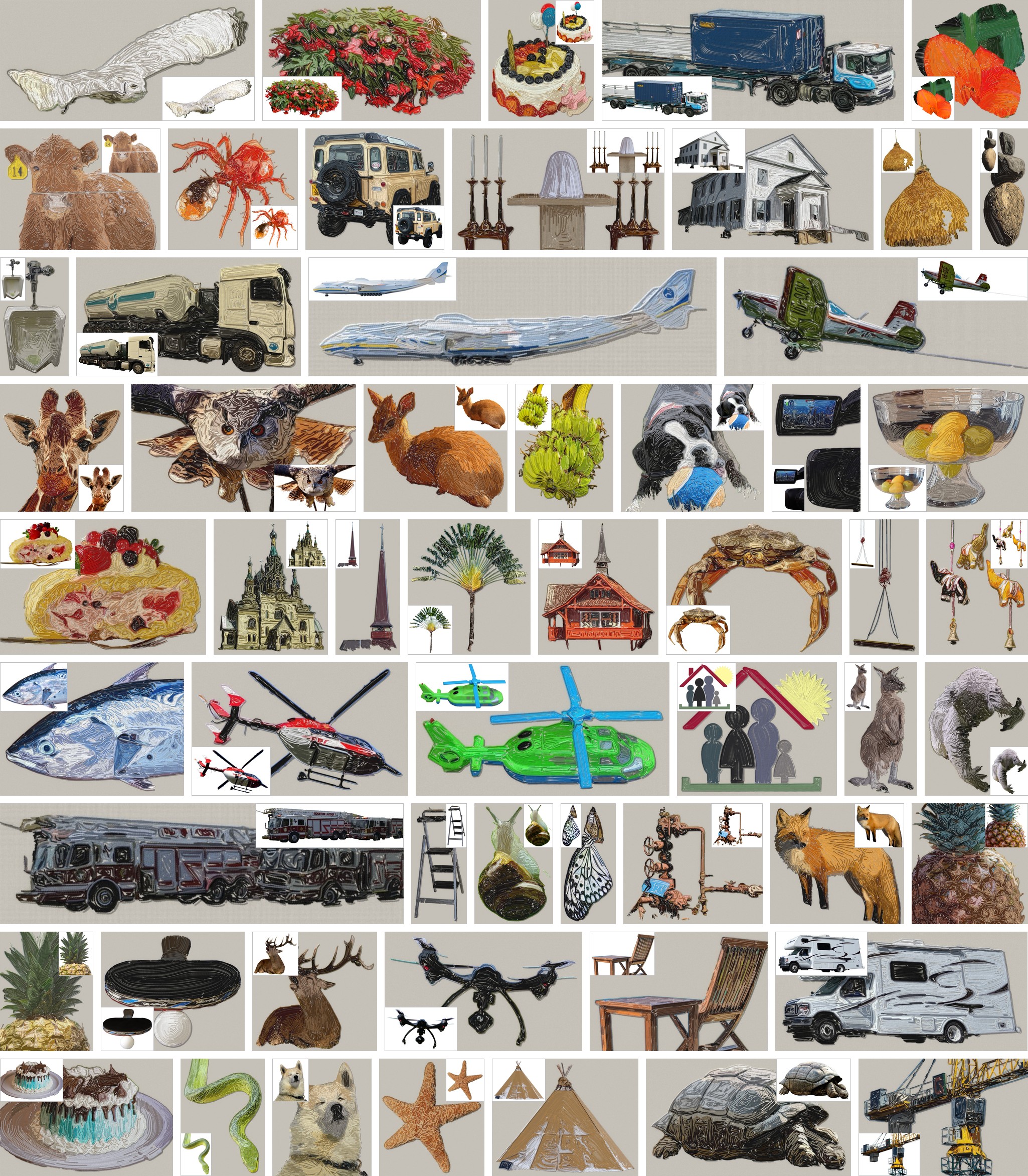}
\caption{The 57 of the 100 test patterns that show no person, legible text, or brand, by image number. Insets: the input images.}
\label{fig:supp-test-gallery}
\end{figure*}

\begin{figure*}[p]
\centering
\includegraphics[width=6.835in]{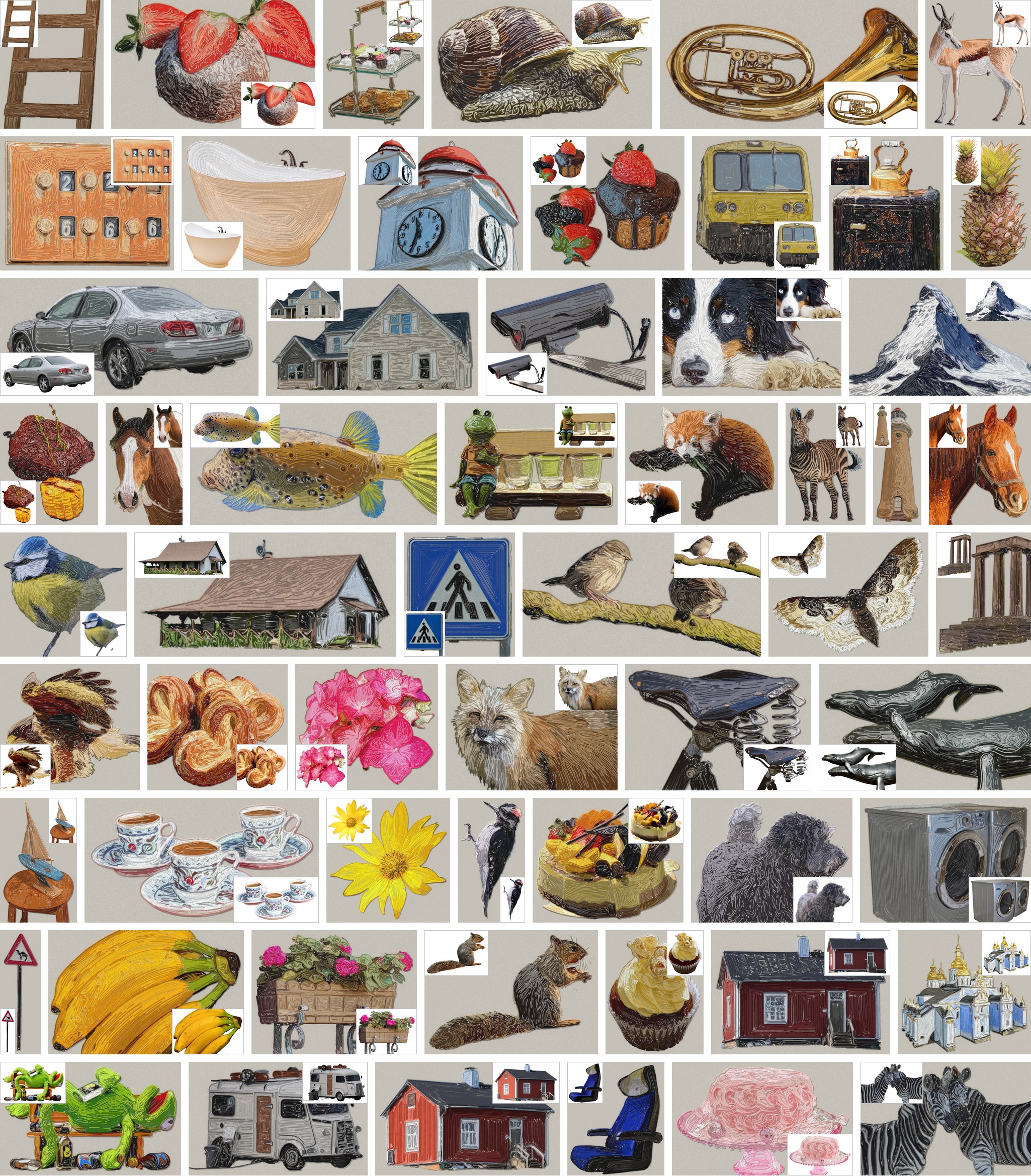}
\caption{More patterns (174 on 3 pages), in the order of the pairwise ranking (continued in \cref{fig:supp-wall-b}). Insets: the input images.}
\label{fig:supp-wall-a}
\end{figure*}

\begin{figure*}[p]
\centering
\includegraphics[width=6.835in]{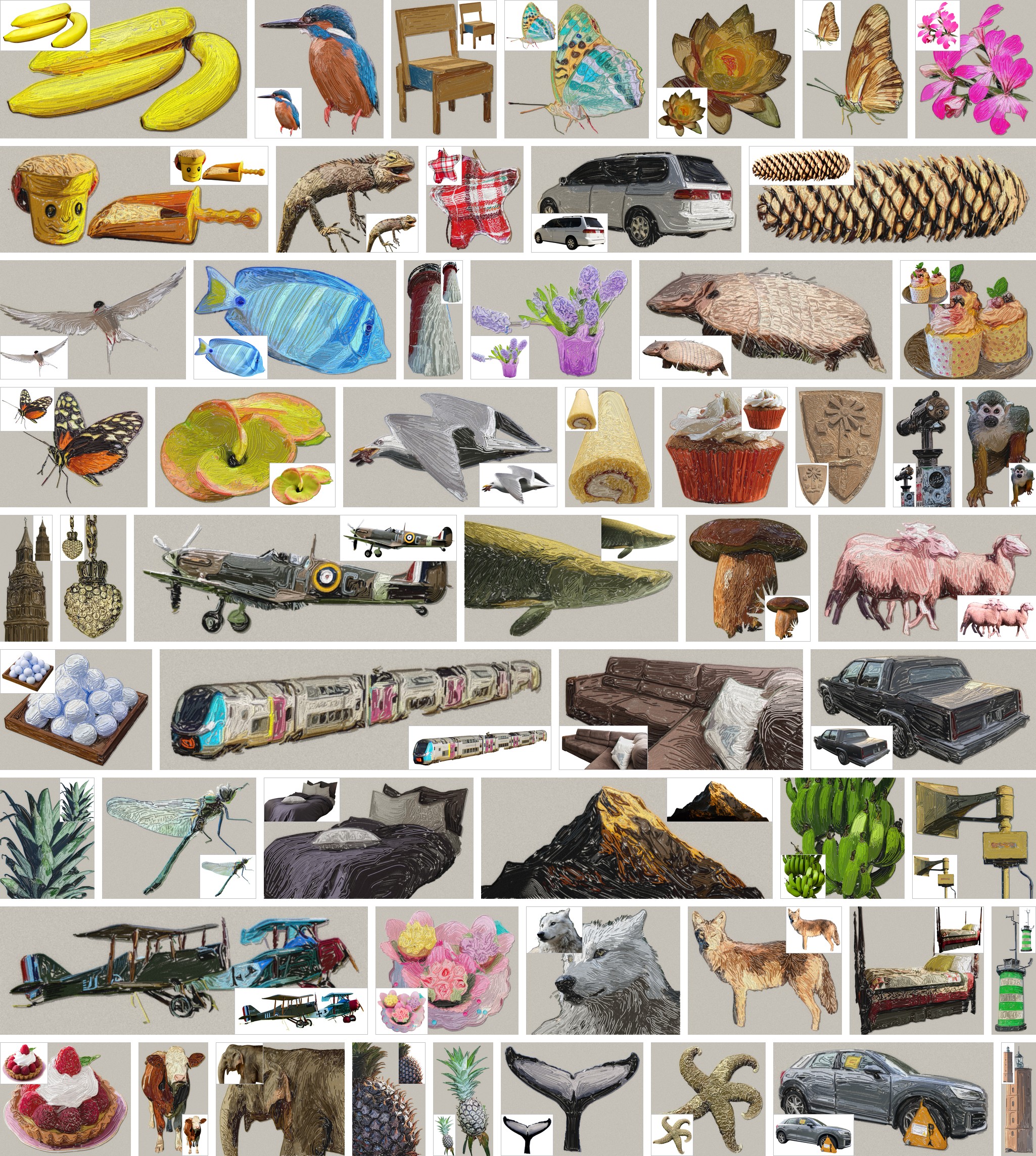}
\caption{More patterns, in the order of the pairwise ranking, continued from \cref{fig:supp-wall-a} (continued in \cref{fig:supp-wall-c}). Insets: the input images.}
\label{fig:supp-wall-b}
\end{figure*}

\begin{figure*}[p]
\centering
\includegraphics[width=6.835in]{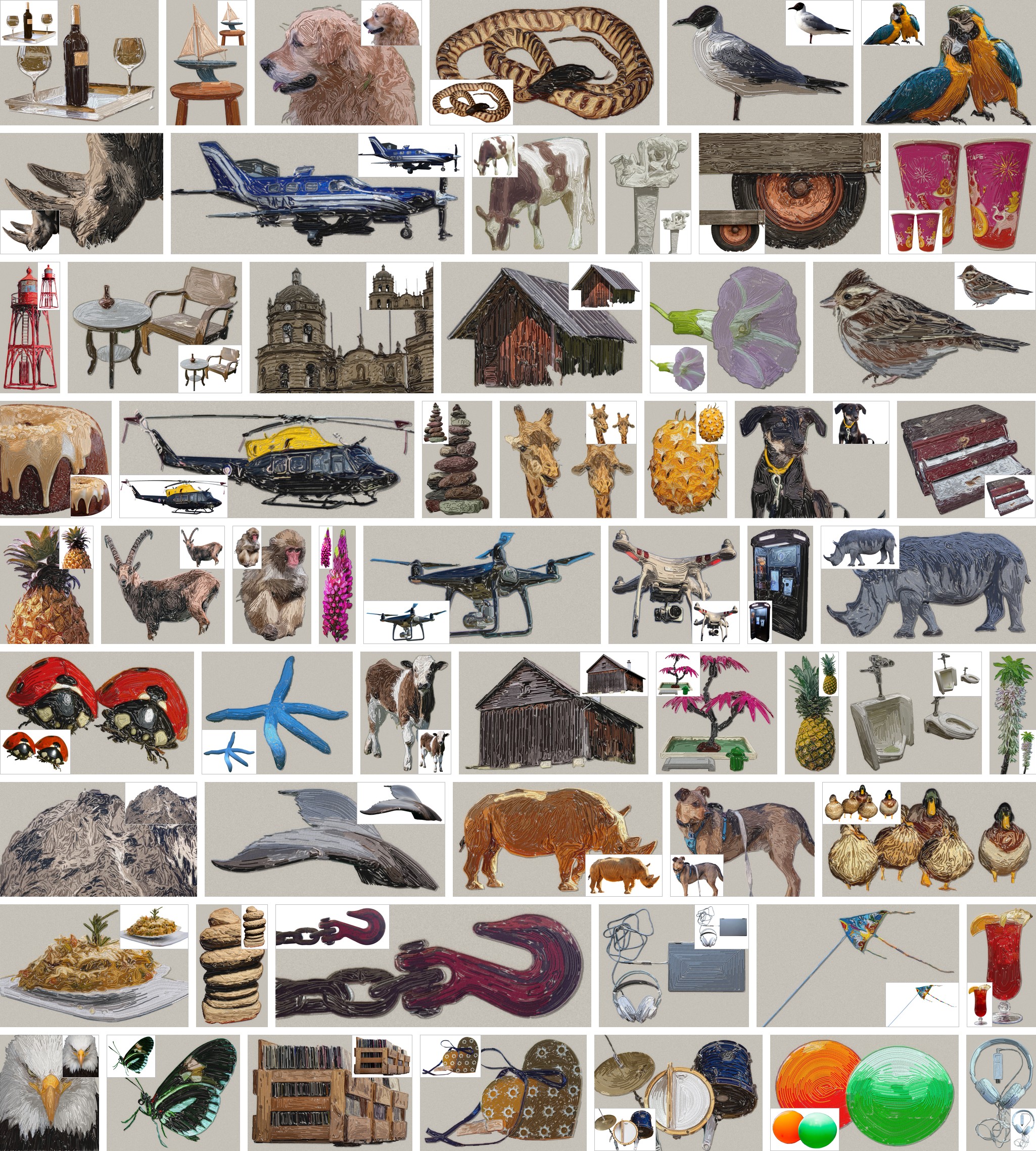}
\caption{More patterns, in the order of the pairwise ranking, continued from \cref{fig:supp-wall-b}. Insets: the input images.}
\label{fig:supp-wall-c}
\end{figure*}

\fi

\end{document}